\pdfoutput=1
\documentclass[10pt,twocolumn,letterpaper]{article}
\usepackage{iftex}
\ifPDFTeX
  \ifnum\pdfoutput=0
    \PassOptionsToPackage{dvipdfmx}{graphicx}
    \PassOptionsToPackage{dvipdfmx}{xcolor}
    \PassOptionsToPackage{dvipdfmx}{hyperref}
  \fi
\fi
\usepackage[pagenumbers]{cvpr}
\title{Conserving Relevance in Explaining Transformers\\with Layer-Wise Relevance Propagation}
\author{Ukyo Hayashi \qquad Yoshimasa Tsuruoka\\
The University of Tokyo\\
{\tt\small \{u.hayashi, tsuruoka\}@logos.t.u-tokyo.ac.jp}}

\usepackage{iftex}
\ifXeTeX
  \usepackage{xeCJK}
  \setCJKsansfont{Hiragino Sans W3}
  \setCJKmonofont{Hiragino Sans W3}
  \xeCJKDeclareCharClass{CJK}{"2460->"2473}
\fi
\usepackage{multirow}
\usepackage{makecell}
\usepackage{placeins}
\usepackage{bm}
\usepackage{algorithm}
\usepackage{algpseudocode}
\usepackage{listings}

\definecolor{codegreen}{rgb}{0,0.5,0}
\definecolor{codegray}{rgb}{0.4,0.4,0.4}
\definecolor{codepurple}{rgb}{0.5,0,0.7}
\definecolor{codeblue}{rgb}{0.1,0.2,0.7}
\definecolor{backcolour}{rgb}{0.97,0.98,0.99}

\lstdefinestyle{pythonstyle}{
    backgroundcolor=\color{backcolour},   
    commentstyle=\color{codegreen}\itshape,
    keywordstyle=\color{codeblue}\bfseries,
    numberstyle=\tiny\color{codegray},
    stringstyle=\color{codepurple},
    basicstyle=\ttfamily\scriptsize,
    breakatwhitespace=false,         
    breaklines=true,                 
    captionpos=b,                    
    keepspaces=true,                 
    numbers=left,                    
    numbersep=5pt,                  
    showspaces=false,                
    showstringspaces=false,
    showtabs=false,                  
    tabsize=2,
    language=Python,
    frame=single,
    rulecolor=\color{black!15}
}

\definecolor{cvprblue}{rgb}{0.21,0.49,0.74}
\usepackage{xr}
\usepackage[pagebackref,breaklinks,colorlinks,allcolors=cvprblue]{hyperref}
\makeatletter
\newcommand{\cvprexternaldocument}[1]{%
  \begingroup
  \def\XR@addURL##1{\cvpr@numberonly##1{}{}{}{}\@nil}%
  \def\cvpr@numberonly##1##2##3\@nil{\unexpanded{{##1}{##2}{}{}{}}}%
  \externaldocument[][nocite]{#1}%
  \endgroup
}
\AtBeginDocument{%
  \NewCommandCopy\cvpr@originalref\ref
  \RenewDocumentCommand\ref{s m}{%
    \IfBooleanTF{#1}{\cvpr@originalref*{#2}}{%
      \begingroup
      \edef\cvpr@anchor{\getrefbykeydefault{#2}{anchor}{}}%
      \ifx\cvpr@anchor\@empty
        \cvpr@originalref*{#2}%
      \else
        \cvpr@originalref{#2}%
      \fi
      \endgroup
    }%
  }%
}
\makeatother

\usepackage{stfloats}
\begin{document}
\maketitle
\begin{abstract}
Layer-wise Relevance Propagation (LRP) is widely used in computer vision to explain the predictions of neural networks: the method propagates relevance layer by layer from the output back to the input pixels while conserving the total relevance. LRP has been extended to Transformers, but no existing extension simultaneously achieves numerical stability, distributes relevance to the query and key, and conserves relevance in Transformers. We build on Attention-Aware LRP (AttnLRP), which is numerically stable and distributes relevance to the query and key but does not conserve relevance in attention, owing to linearization error and the structural bias of softmax. To satisfy all three, we extend AttnLRP with two propagation rules, each of which eliminates one of these causes. (1) Softmax-IG is a softmax propagation rule based on Integrated Gradients that eliminates linearization error; its discretized version includes the softmax rule of AttnLRP as a special case, and its linearization error asymptotically converges to zero as the number of integration points grows. (2) Bias-to-V redirects the relevance that would otherwise flow into the structural bias to the value. In experiments using ten Vision Transformer models, we show that the propagation rules obtained by integrating both proposed rules into AttnLRP stably distribute relevance to the query and key while conserving total relevance in attention, and thus in Transformers, as the number of integration points increases. We also show that, for most models, explanation performance, as measured by a segmentation test, can be improved by incorporating one or both of the proposed propagation rules.
\end{abstract}

\section{Introduction}
\label{sec:intro}

\providecommand{\figoneblock}{sec/fig1_L4c}
\begin{figure*}[t]
  \centering
  \includegraphics[width=\textwidth]{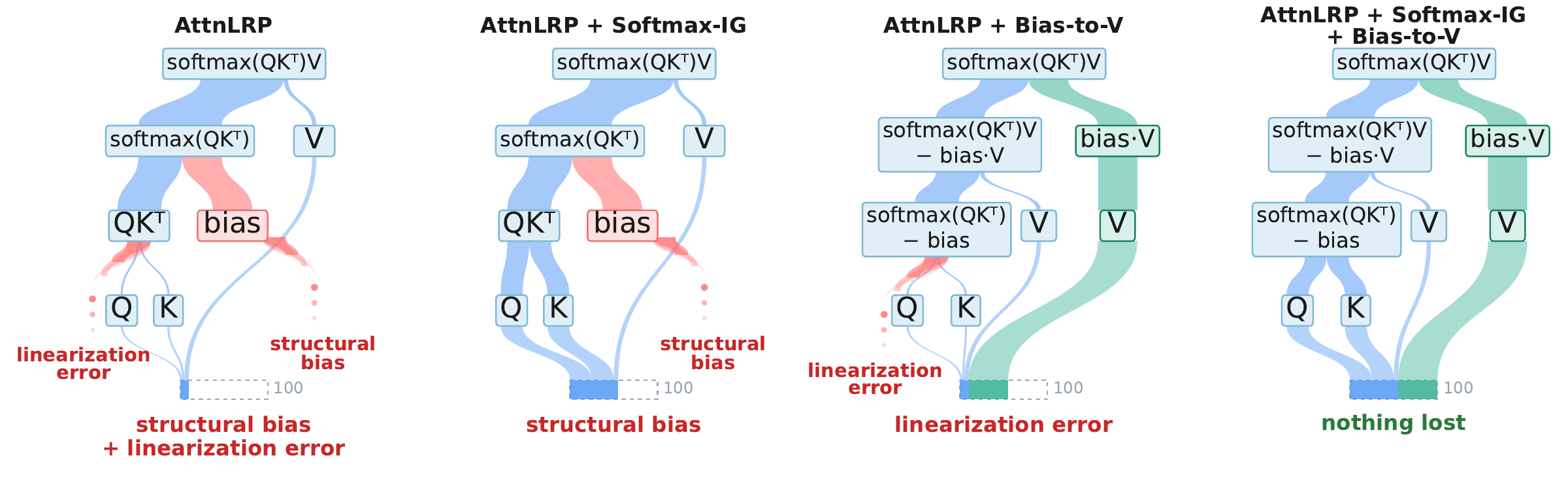}
  \caption[]{\textbf{Where relevance is lost in attention.} Each panel shows how relevance flows from the attention output $\mathrm{softmax}(QK^\top)V$ to $Q$, $K$, and $V$ under, from left to right, AttnLRP, AttnLRP + Softmax-IG, AttnLRP + Bias-to-V, and AttnLRP + Softmax-IG + Bias-to-V. Ribbon widths illustrate the amount of relevance. Red ribbons are relevance lost to linearization error or structural bias, where bias is the output of softmax when $QK^\top = \mathbf 0$. Green ribbons are relevance that Bias-to-V passes to $V$. The bar at the bottom shows the percentage of the output relevance that reaches $Q$, $K$, and $V$. AttnLRP + Softmax-IG + Bias-to-V, which combines the two rules, conserves the total relevance in attention.}
  \label{fig:flow_maps}
\end{figure*}

\begin{figure}[t]
  \centering
  \includegraphics[width=\columnwidth]{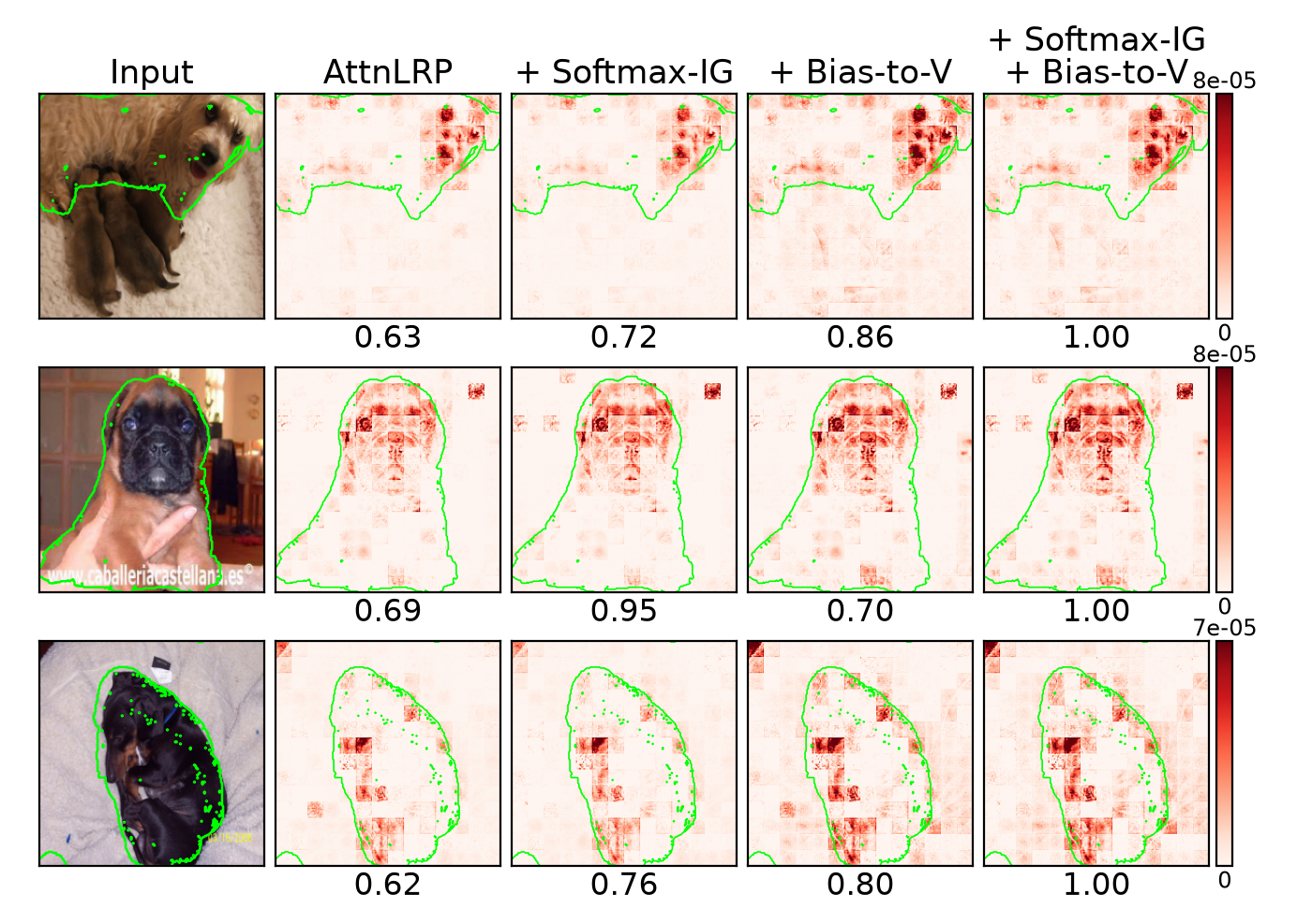}
  \caption[]{\textbf{Relevance maps of DeiT-Base} on ImageNet-Segmentation for the first three images in evaluation order. The green contour shows the object region. The four maps of each image share one linear color scale; the number under each map is the relevance reaching the input image and learned parameters divided by the output relevance.}
  \label{fig:maps3}
\end{figure}

AI now makes decisions from images in fields where its output directly affects people or objects, such as medical imaging and robotics~\cite{shamshad2023medical,zitkovich2023rt2,kim2024openvla}. In these fields, it must be verified that AI bases its output on correct evidence~\cite{amann2020explainability,tonekaboni2019clinicians}, because studies have shown that some models predict correctly by relying on shortcuts, i.e., spurious cues in the image, rather than on correct evidence~\cite{lapuschkin2019unmasking,degrave2021covid,geirhos2020shortcut}. Since more and more models in these fields are based on Transformers, explainable AI that can be applied to Transformers is needed~\cite{shamshad2023medical}.

Layer-wise Relevance Propagation (LRP) is one of the first explainable AI methods used to find such shortcuts~\cite{lapuschkin2016analyzing,lapuschkin2019unmasking}. LRP calculates the relevance of each input, i.e., how much the input contributes to the output, by propagating relevance from the output to the input layer by layer~\cite{bach2015lrp,montavon2017dtd}. LRP methods for Transformers before CP-LRP~\cite{ali2022xai}, such as those of Voita et al.~\cite{voita2021analyzing} and Chefer et al.~\cite{chefer2021transformer}, distributed relevance to the query and key while conserving the total relevance (with one exception; see Table~\ref{tab:related_methods}), but were numerically unstable~\cite{chefer2021transformer,achtibat2024attnlrp}. Conserving the total relevance matters because, when relevance is lost, the explanation does not account for part of the output. CP-LRP passed relevance only to the value, which made the propagation stable but kept relevance from reaching the query and key. Achtibat et al.~\cite{achtibat2024attnlrp} proposed AttnLRP, which stably distributes relevance to the query and key so that the query and key themselves can also be explained. They also reported that AttnLRP achieves higher faithfulness than simple explainable AI methods such as Input$\times$Gradient~\cite{shrikumar2016notjust}, Attention Rollout~\cite{abnar2020rollout}, and KernelSHAP~\cite{lundberg2017shap}.

One problem with AttnLRP is, however, that the total relevance changes as it passes through attention~\cite{achtibat2024attnlrp}: apart from the small constants added to denominators to prevent division by zero, attention is the only component in which AttnLRP passes part of the relevance to neither the inputs nor learned parameters. You et al.~\cite{you2025lrpvsloo} hypothesized that the softmax propagation rule of AttnLRP introduces at least two types of error: linearization error and structural bias. Linearization error arises because the softmax rule of AttnLRP linearizes softmax by a first-order Taylor expansion around the observed logits, and this linearization fails to capture the non-local changes of softmax~\cite{you2025lrpvsloo}. Structural bias arises because softmax has a bias, i.e., a nonzero output even when all logits are zero, and AttnLRP does not pass the relevance assigned to the bias on to the query, key, or value. Figure~\ref{fig:flow_maps} illustrates where relevance is lost in attention under AttnLRP and under the rules we propose.

To eliminate linearization error and structural bias, we propose two new propagation rules. First, we replace the gradient of softmax at the input logits with the gradient of softmax integrated along the path from zero to the input logits, i.e., Integrated Gradients (IG)~\cite{sundararajan2017ig}. This rule, which we call Softmax-IG, eliminates linearization error.

Second, we pass the relevance that AttnLRP assigns to the bias of softmax on to the value. We do this by separating the product of the bias and the value from the attention output and passing all the relevance of this product to the value (Fig.~\ref{fig:flow_maps}). This rule, which we call Bias-to-V, eliminates structural bias.

We theoretically show that the propagation rules that integrate both rules into AttnLRP distribute relevance to the query and key, are numerically stable, and conserve the total relevance in attention and thus in Transformers, apart from the small constants added to denominators.

In experiments, we use the discretized version of Softmax-IG. On DeiT~\cite{touvron2021deit}, its linearization error converges to zero in inverse proportion to the number of integration points; with 128 integration points, the relevance loss in attention with both rules is 0.1--0.2\% (Fig.~\ref{fig:maps3}), and the computation time is 1.4--1.6 times that of AttnLRP. Compared with AttnLRP on ten Vision Transformers (ViTs), adding Softmax-IG improves explanation performance on 8, adding Bias-to-V degrades it on 6, and adding both improves it on 5 and degrades it on the other 5.

Our contribution is twofold:
\begin{enumerate}
  \item \textbf{Theory.} We propose Softmax-IG and Bias-to-V, which eliminate linearization error and structural bias, respectively, while keeping the path of relevance to the query and key, and show that applying both rules conserves the total relevance in attention.
  \item \textbf{Experiments.} We show that incorporating one or both of the proposed rules into AttnLRP improves explanation performance on most of the 10 ViTs. Either rule alone reduces the relevance loss in attention, and with both rules, the loss asymptotically converges to zero as the number of integration points grows.
\end{enumerate}
These rules can be applied to other AttnLRP-based methods, such as PA-LRP~\cite{bakish2025palrp}.

\section{Related Work}
\label{sec:related}

In this section, we review LRP-based methods for Transformers and Integrated Gradients.
Section~\ref{sec:related_lrp} contrasts existing Transformer LRP methods across key trade-offs and outlines the propagation rules of AttnLRP, while Section~\ref{sec:related_ig} introduces Integrated Gradients and reviews a prior study applying it to softmax.

\subsection{LRP-based Methods}
\label{sec:related_lrp}

\begin{table}[t]
\centering
\footnotesize
\setlength{\tabcolsep}{3.5pt}
\caption{Comparison of LRP methods for Transformers. $^\dagger$Voita et al.~\cite{voita2021analyzing} claim to conserve the total relevance, but Achtibat et al.~\cite{achtibat2024attnlrp} proved that their rule for the bilinear matrix multiplication in attention violates conservation.}
\label{tab:related_methods}
\begin{tabular}{@{}lccc@{}}
\toprule
Method & Stable & \makecell{Distributes\\to Q\&K} & \makecell{Conserves\\Total Relevance\\in Transformers} \\
\midrule
\makecell[l]{Voita et al.~\cite{voita2021analyzing} /\\ Chefer et al.~\cite{chefer2021transformer}} & $\times$ & \checkmark & \checkmark$^\dagger$ \\
\addlinespace[2pt]
\makecell[l]{CP-LRP~\cite{ali2022xai}} & \checkmark & $\times$ & \checkmark \\
\addlinespace[2pt]
\makecell[l]{AttnLRP~\cite{achtibat2024attnlrp} /\\ PA-LRP~\cite{bakish2025palrp}} & \checkmark & \checkmark & $\times$ \\
\midrule
\makecell[l]{\textit{(Ours)} AttnLRP\\ \quad{} + Softmax-IG\\ \quad{} + Bias-to-V} & \checkmark & \checkmark & \checkmark \\
\bottomrule
\end{tabular}
\end{table}

\paragraph{2.1.1 LRP for Transformers.}
Early approaches extending LRP to Transformers distributed relevance to both query and key representations through softmax, but they were susceptible to numerical instability because they enforced conservation of the total relevance~\cite{chefer2021transformer,achtibat2024attnlrp} (Table~\ref{tab:related_methods}).
CP-LRP~\cite{ali2022xai} passes relevance in attention only to the value, which is stable, but the query and key receive none.
Achtibat et al.~\cite{achtibat2024attnlrp} pointed out that this makes it impossible to explain the query and key themselves.
To address this, they proposed AttnLRP, which stably distributes relevance to the query and key through softmax, but at the cost of not conserving total relevance.
PA-LRP extended AttnLRP to explicitly handle positional encodings while retaining its softmax rule~\cite{bakish2025palrp}, thus sharing the same relevance loss.
Thus, no existing LRP-based method simultaneously achieves numerical stability, relevance distribution to the query and key, and conservation of the total relevance in attention, and thus in Transformers.

CP-LRP showed that, when Gradient$\times$Input is viewed as an LRP rule, two components of a Transformer break conservation, attention heads and LayerNorm, and replaced the rule in each with one that conserves the total relevance~\cite{ali2022xai}. AttnLRP handles LayerNorm in the same conservative way as CP-LRP~\cite[App.~A.2.2]{achtibat2024attnlrp}, so its relevance is lost only in attention.

\paragraph{2.1.2 Relevance rules of AttnLRP.}
Building on Deep Taylor Decomposition~\cite{montavon2017dtd}, AttnLRP derives relevance propagation rules using first-order Taylor decompositions~\cite{achtibat2024attnlrp}. We summarize the rules relevant to our attention analysis below:
\begin{itemize}
  \item \textbf{Case 1 (Linear terms, constant $\times$ variable):} All the relevance of the term is assigned to the variable:
  \begin{equation}
    R(x_i) = \sum_j x_i \frac{\partial y_j}{\partial x_i}(\mathbf x)\,\frac{R(y_j)}{y_j(\mathbf x)}.
  \end{equation}
  \item \textbf{Case 2 (Bilinear terms, variable $\times$ variable):} The relevance of the term is divided equally between the two variables:
  \begin{equation}
    R(x_i) = \frac{1}{2} \sum_j x_i \frac{\partial y_j}{\partial x_i}(\mathbf x)\,\frac{R(y_j)}{y_j(\mathbf x)}.
  \end{equation}
  \item \textbf{Case 3 (Constant terms, bias $b_j$):} All the relevance of the term is assigned to the bias term:
  \begin{equation}
    R(b_j) = b_j\,\frac{R(y_j)}{y_j(\mathbf x)}.
  \end{equation}
\end{itemize}
Where the $\epsilon$-rule is used, a small constant is added to the denominator $y_j(\mathbf x)$ to prevent division by zero; it absorbs a negligible amount of relevance~\cite{achtibat2024attnlrp}.

\subsection{Integrated Gradients}
\label{sec:related_ig}

Sundararajan et al.~\cite{sundararajan2017ig} pointed out that methods assigning attribution in proportion to the product of the input and its gradient yield zero attribution in locally flat regions, even when the output differs from that at the baseline.
To address this problem, they proposed Integrated Gradients (IG), which integrates the gradient along the straight-line path from a baseline $\mathbf x'$ to the input $\mathbf x$:
\begin{equation}
  \mathrm{IG}_i(\mathbf x) = (x_i - x'_i)\int_0^1 \frac{\partial F}{\partial x_i}\big(\mathbf x' + \alpha(\mathbf x - \mathbf x')\big)\,d\alpha .
  \label{eq:ig}
\end{equation}
IG satisfies completeness, i.e., the sum of the attributions equals the difference between the output at the input and that at the baseline: $\sum_i \mathrm{IG}_i(\mathbf x) = F(\mathbf x) - F(\mathbf x')$~\cite{sundararajan2017ig}.

IG has also been applied to softmax in ACC++~\cite{franco2026accpp}, which scores how much each component contributes to an attention weight in order to find a circuit, i.e., the components of a language model and the connections between them, used for a prediction.

\section{Theory and Proposed Methods}
\label{sec:theory}

In this section, we propose AttnLRP + Softmax-IG, which eliminates the relevance loss caused by linearization error, together with its discretized version, AttnLRP + Softmax-IG ($M = m$) (Sec.~\ref{sec:softmax_ig}); AttnLRP + Bias-to-V, which eliminates the relevance loss caused by structural bias (Sec.~\ref{sec:btv}); and AttnLRP + Softmax-IG + Bias-to-V, which applies both rules and thereby satisfies all three properties in Table~\ref{tab:related_methods}: it distributes relevance to the query and key (Sec.~\ref{sec:softmax_ig}), conserves the total relevance in Transformers (Sec.~\ref{sec:conservation}), and is numerically stable (Sec.~\ref{sec:stability}).

Let $Q$, $K$, and $V$ be the query, key, and value matrices of an attention head, let $X = QK^\top$, let $C$ be the causal mask, let $Y = \mathrm{softmax}(X + C)$, and let $O = YV$.
Let $n_j$ be the number of elements in the $j$-th row that are not masked by $C$ ($i, k = 1, \dots, n_j$), let $\mathbf x_j$ be the $j$-th row of $X$, and let $x_{ji}$ and $y_{jk}$ be the elements of $X$ and $Y$.

\subsection{Generalizing the Softmax Rule (Softmax-IG)}
\label{sec:softmax_ig}

Softmax-IG replaces the gradient of softmax in the softmax rule of AttnLRP with the gradient integrated along the path from zero to the input logits.
The softmax rule of AttnLRP (Sec.~2.1.2) is
\begin{equation}
  R(x_{ji}) = \sum_k x_{ji} \frac{\partial y_{jk}}{\partial x_{ji}}(\mathbf x_j)\,c_{jk},
  \label{eq:attnlrp_softmax}
\end{equation}
where, by Case~2 applied to $O = YV$,
\begin{equation}
  c_{jk} = \frac{R(y_{jk})}{y_{jk}(\mathbf x_j)} = \sum_d \frac{V_{kd}\,R(O_{jd})}{2\,O_{jd}}.
  \label{eq:c}
\end{equation}
Replacing $x_{ji}\,\partial y_{jk}/\partial x_{ji}(\mathbf x_j)$ with $\mathrm{IG}_i$ in Eq.~(\ref{eq:ig}), where $F = y_{jk}$, $\mathbf x = \mathbf x_j$, and $\mathbf x' = \mathbf 0$, we obtain
\begin{equation}
  R(x_{ji}) = \sum_k x_{ji} \left[\int_0^1 \frac{\partial y_{jk}}{\partial x_{ji}}(\alpha\mathbf x_j)\,d\alpha\right] c_{jk}.
  \label{eq:softmax_ig}
\end{equation}
We discretize the integral with the $M$-point right Riemann sum:
\begin{equation}
  R(x_{ji}) = \sum_k x_{ji} \left[\frac{1}{M}\sum_{t=1}^{M}\frac{\partial y_{jk}}{\partial x_{ji}}\Big(\frac{t}{M}\mathbf x_j\Big)\right] c_{jk}.
  \label{eq:softmax_ig_m}
\end{equation}
We use the right Riemann sum so that Eq.~\eqref{eq:softmax_ig_m} generalizes the softmax rule of AttnLRP: with $M = 1$, it is identical to that rule.
As in AttnLRP, this rule still passes relevance from $Y$ to $X$, and hence to the query and key.
We refer to this rule with $M \to \infty$, i.e., Eq.~\eqref{eq:softmax_ig}, as Softmax-IG.
AttnLRP with its softmax rule replaced by Eq.~\eqref{eq:softmax_ig} is denoted AttnLRP + Softmax-IG, and that with Eq.~\eqref{eq:softmax_ig_m} at $M = m$, its discretized version, is denoted AttnLRP + Softmax-IG ($M = m$).

\subsection{Routing the Structural Bias to V (Bias-to-V)}
\label{sec:btv}

We propose Bias-to-V, a rule that passes to $V$ the relevance that AttnLRP assigns to the structural bias $\mathbf b = \mathrm{softmax}(\mathbf 0 + C)$, without changing the relevance of $X$, and hence of the query and key.
AttnLRP distributes the relevance of $O = YV$ in two steps: first, it divides the relevance equally between $Y$ and $V$ (Case~2 in Sec.~2.1.2)~\cite{achtibat2024attnlrp}; second, it propagates the relevance of $Y$ to $X$ by its softmax rule.
In the second step, part of the relevance flows to $\mathbf b$ (Case~3).
However, since $\mathbf b$ is a constant multiplied by $V$ in $O = YV$, this relevance should be passed to $V$ according to Case~1.
Therefore, we split $O = YV$ into $(Y - \mathbf b)V + \mathbf b V$, and distribute the relevance of $(Y - \mathbf b)V$ by Case~2 and that of $\mathbf b V$ by Case~1.

For $V$, summing the relevance that $V$ receives from $(Y - \mathbf b)V$ and from $\mathbf b V$, we have
\begin{equation}
  R(V_{kd}) = \sum_j \Big(\frac{y_{jk} - b_{jk}}{2} + b_{jk}\Big)\frac{V_{kd}\,R(O_{jd})}{O_{jd}}.
  \label{eq:btv_v}
\end{equation}
Summing Eq.~\eqref{eq:btv_v} over $d$ and using Eq.~\eqref{eq:c}, we have
\begin{equation}
  \sum_d R(V_{kd}) = \sum_j (y_{jk} + b_{jk})\,c_{jk}.
  \label{eq:btv_v_sum}
\end{equation}
Next, we consider the relevance of $X$, which is propagated from $y_{jk} - b_{jk}$ by the softmax rule of AttnLRP:
\begin{align*}
  R(x_{ji}) &= \sum_k x_{ji}\frac{\partial (y_{jk} - b_{jk})}{\partial x_{ji}}(\mathbf x_j)\sum_d \frac{V_{kd}\,R(O_{jd})}{2\,O_{jd}}\\
  &= \sum_k x_{ji}\frac{\partial y_{jk}}{\partial x_{ji}}(\mathbf x_j)\,c_{jk},
\end{align*}
which equals Eq.~\eqref{eq:attnlrp_softmax}, where the first equality applies Case~2 to $(Y - \mathbf b)V$, and the second uses Eq.~\eqref{eq:c} and the fact that $\mathbf b$ does not depend on $\mathbf x_j$.
Therefore, Bias-to-V does not change the relevance of the logits, and thus does not change that of the query and key either.

\subsection{Conserving the Total Relevance in Attention}
\label{sec:conservation}

We propose to apply both Softmax-IG and Bias-to-V to AttnLRP, and denote the result AttnLRP + Softmax-IG + Bias-to-V.
We show that it conserves the total relevance in attention, i.e., the total relevance of the logits and $V$ equals that of $O$.

By Sec.~\ref{sec:btv}, Bias-to-V does not change the relevance of the logits, so this method also computes the relevance of the logits by Eq.~\eqref{eq:softmax_ig}.
Summing Eq.~\eqref{eq:softmax_ig} over $i$, by completeness, we have
\begin{equation}
  \sum_i R(x_{ji}) = \sum_k \big(y_{jk} - b_{jk}\big)\,c_{jk}.
  \label{eq:sum_x}
\end{equation}
By Eqs.~\mbox{\eqref{eq:c}--\eqref{eq:sum_x}},
\begin{equation}
  \sum_{j,i} R(x_{ji}) + \sum_{k,d} R(V_{kd}) = \sum_{j,d} R(O_{jd}),
  \label{eq:conserve}
\end{equation}
i.e., the total relevance passed to the logits and $V$ equals the total relevance flowing into attention.
Since AttnLRP loses relevance only in attention (Sec.~2.1.1), AttnLRP + Softmax-IG + Bias-to-V conserves the total relevance in Transformers.

\subsection{Numerical Stability}
\label{sec:stability}

We show that Softmax-IG and Bias-to-V do not impair the numerical stability of AttnLRP.
Achtibat et al. observe that assigning non-zero relevance to a variable whose value is 0 makes the division of relevance by that value unstable, which AttnLRP avoids~\cite{achtibat2024attnlrp}.
In AttnLRP, division appears only in this form, such as $R(y_{jk})/y_{jk}(\mathbf x_j)$ in Eq.~\eqref{eq:c}; we therefore call relevance propagation numerically stable if $R(v)/v$ is finite for every variable $v$.
AttnLRP satisfies this, since its rules assign relevance proportional to the value.
It thus suffices to show that if $R(O_{jd})/O_{jd}$ is finite, so are $R(x_{ji})/x_{ji}$ and $R(V_{kd})/V_{kd}$.
Then $c_{jk}$ is also finite by Eq.~\eqref{eq:c}.
Because, at any point,
\begin{equation}
  \sum_k \left|\frac{\partial y_{jk}}{\partial x_{ji}}\right| = 2y_{ji}(1 - y_{ji}) \le \frac12,
  \label{eq:stab_grad}
\end{equation}
Eq.~\eqref{eq:softmax_ig_m} with $M = m$ gives
\begin{equation}
  \left|\frac{R(x_{ji})}{x_{ji}}\right| \le \frac12 \max_k |c_{jk}|,
  \label{eq:stab_x}
\end{equation}
which is finite.
Also, because $0 \le y_{jk}, b_{jk} \le 1$, Eq.~\eqref{eq:btv_v} gives
\begin{equation}
  \left|\frac{R(V_{kd})}{V_{kd}}\right| \le \sum_j \left|\frac{R(O_{jd})}{O_{jd}}\right|,
  \label{eq:stab_v}
\end{equation}
which is also finite.
Since $R(x_{ji}) = x_{ji} \times$ (a finite value) and $R(V_{kd}) = V_{kd} \times$ (a finite value), a variable whose value is 0 receives relevance 0.
In the same way, the ratios are also finite for Eq.~\eqref{eq:softmax_ig}, i.e., as $m \to \infty$, so AttnLRP + Softmax-IG + Bias-to-V is also numerically stable.

\providecommand{\better}{\,\textcolor{blue}{\scalebox{0.7}{$\blacktriangle$}}}
\providecommand{\worse}{\,\textcolor{red}{\scalebox{0.7}{$\blacktriangledown$}}}
\providecommand{\nomark}{\,\phantom{\scalebox{0.7}{$\blacktriangle$}}}

\section{Experiments}
\label{sec:experiments}

We conduct experiments to answer the following four questions:
(Q1) How do explanation performance, computation time, and the relevance loss caused by linearization error change as $M$ of Softmax-IG increases? (Sec.~\ref{sec:exp_m})
(Q2) Does adding Bias-to-V to AttnLRP or to AttnLRP + Softmax-IG ($M = m$) eliminate the relevance loss in attention and improve explanation performance? (Sec.~\ref{sec:exp_btv})
(Q3) Do Softmax-IG ($M = 128$), Bias-to-V, or both improve explanation performance across many ViTs? (Sec.~\ref{sec:exp_vit})
(Q4) At what level of attention concentration does Softmax-IG ($M = 128$) improve explanation performance the most? (Sec.~\ref{sec:exp_bands})

To answer them, we compared four methods: AttnLRP, AttnLRP + Softmax-IG ($M = m$), AttnLRP + Bias-to-V, and AttnLRP + Softmax-IG ($M = m$) + Bias-to-V. We evaluated them on ten ViTs (DeiT in three sizes and seven other ViTs), following the evaluation protocols of PA-LRP~\cite{bakish2025palrp} and LibraGrad~\cite{mehri2025libragrad}. Appendix~\ref{sec:app_llm} reports the same comparison on nine LLMs, with similar results.

We compared each method with AttnLRP. A value is better (\better) or worse (\worse) than that of AttnLRP only when the difference exceeds one standard error (1SE) of the better value. The $\pm$ in the tables denotes the standard error across images. We judged whether each model was improved or degraded as follows. For DeiT, we took the majority of the three segmentation-test metrics.

\subsection{Segmentation Test, Computation Time, and Relevance Loss over \texorpdfstring{$M$}{M}}
\label{sec:exp_m}

To answer Q1, we evaluated AttnLRP + Softmax-IG ($M = m$) for $m = 1, 2, 4, \dots, 512$ on DeiT-Tiny, DeiT-Small, and DeiT-Base~\cite{touvron2021deit}. We ran the segmentation test on all 4,276 images of ImageNet-Segmentation~\cite{guillaumin2014imagenet}, and measured computation time and the relevance loss caused by linearization error on 50 and 200 ImageNet~\cite{russakovsky2015ilsvrc} validation images, respectively.

The segmentation test~\cite{chefer2021transformer} measures how well the pixels with high relevance overlap the object region, with three metrics: pixel accuracy (pixAcc), mIoU, and mAP (all $\uparrow$). Computation time is the average time from feeding one image to the model until its explanation is returned, which takes one forward and one backward pass. We measured computation time on a single NVIDIA A100 80GB PCIe GPU.

The relevance loss caused by linearization error of an image is
\begin{equation}
  \begin{gathered} L_{\mathrm{lin}} = 1 - \frac{1}{N}\sum_{j=1}^{N} w_j\,\frac{\sum_i R(x_{ji}) + \sum_k b_{jk}c_{jk}}{\sum_k y_{jk}c_{jk}}, \\ w_j = \frac{\left|\sum_k y_{jk}c_{jk}\right|}{\frac{1}{N}\sum_{j'=1}^{N} \left|\sum_k y_{j'k}c_{j'k}\right|}, \end{gathered}
  \label{eq:loss_lin}
\end{equation}
where $j$ runs over all $N$ rows of all softmaxes (all layers and heads). For the $j$-th row, $\sum_k y_{jk}c_{jk}$ is the relevance passed to the softmax output, $\sum_i R(x_{ji})$ is the part of it passed to the logits, and $\sum_k b_{jk}c_{jk}$ is the part passed to the bias of softmax, i.e., the structural bias (Sec.~\ref{sec:btv}). Without linearization error, these two parts add up to the whole (Eq.~\eqref{eq:sum_x}), and the fraction is 1. With the weight $w_j$, which reflects the magnitude of the relevance passed to each row, $L_{\mathrm{lin}}$ is the share of the relevance lost over all rows of softmax. We average $L_{\mathrm{lin}}$ over the 200 images. Appendix~\ref{sec:app_impl} details the implementation, the image selection, and the timing setup.

\begin{figure}[htbp]
  \centering
  \includegraphics[width=\linewidth,height=0.78\textheight,keepaspectratio]{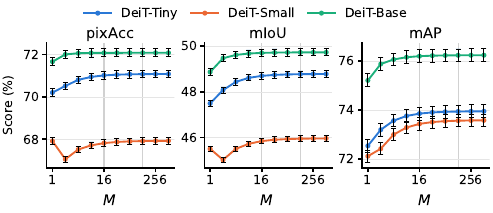}
  \caption{Segmentation test of AttnLRP + Softmax-IG ($M = m$) on DeiT (\%; ImageNet-Segmentation, 4,276 images). $M = 1$ is AttnLRP. Error bars show $\pm 1$ standard error across images. Appendix Table~\ref{tab:41_seg} shows the values.}
  \label{fig:41_seg}
\end{figure}

\begin{figure}[htbp]
  \centering
  \includegraphics[width=\linewidth,height=0.78\textheight,keepaspectratio]{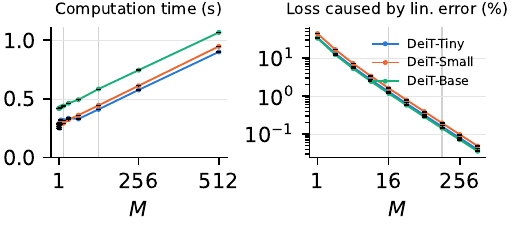}
  \caption{Average computation time to explain one image (left; s, 50 images) and relevance loss caused by linearization error (right; \%, mean over 200 images) of AttnLRP + Softmax-IG ($M = m$) on DeiT. Error bars show $\pm 1$ standard error across images.}
  \label{fig:41_cost_loss}
\end{figure}

\begin{table*}[tp]
  \centering
  \small
  \caption{Relevance loss in attention $L_{\mathrm{attn}}$ (\%, 200 images), segmentation test (ImageNet-Segmentation, 4,276 images), and perturbation test (ImageNet, 5,000 images) on DeiT. Softmax-IG uses $M = 128$. For the two tests, bold: best within 1SE among the four methods; \better/\worse: better/worse than AttnLRP by more than 1SE.}
  \label{tab:42_deit}
  \resizebox{\ifdim\width>\textwidth\textwidth\else\width\fi}{!}{%
  \begin{tabular}{@{}llcccccc@{}}
    \toprule
    & & & \multicolumn{3}{c}{Segmentation test} & \multicolumn{2}{c}{Perturbation test} \\
    \cmidrule(lr){4-6} \cmidrule(l){7-8}
    Model & Method & $L_{\mathrm{attn}}$ $\downarrow$ & pixAcc $\uparrow$ & mIoU $\uparrow$ & mAP $\uparrow$ & Positive $\downarrow$ & Negative $\uparrow$ \\
    \midrule
    Tiny & AttnLRP & 87.3 $\pm$ 1.7\nomark & 70.21 $\pm$ .18\nomark & 47.49 $\pm$ .13\nomark & 72.54 $\pm$ .26\nomark & \textbf{0.0514 $\pm$ .0017}\nomark & 0.2966 $\pm$ .0040\nomark \\
     & + Softmax-IG & 54.3 $\pm$ 1.3\nomark & \textbf{71.08 $\pm$ .18}\better & \textbf{48.77 $\pm$ .14}\better & \textbf{73.94 $\pm$ .27}\better & \textbf{0.0524 $\pm$ .0018}\nomark & \textbf{0.3519 $\pm$ .0041}\better \\
     & + Bias-to-V & 34.6 $\pm$ 0.6\nomark & 65.75 $\pm$ .15\worse & 43.81 $\pm$ .11\worse & 72.20 $\pm$ .26\worse & 0.0546 $\pm$ .0018\worse & 0.2980 $\pm$ .0040\nomark \\
     & + Softmax-IG + Bias-to-V & 0.2 $\pm$ 0.0\nomark & 66.78 $\pm$ .15\worse & 45.11 $\pm$ .11\worse & 73.24 $\pm$ .26\better & 0.0569 $\pm$ .0020\worse & 0.3392 $\pm$ .0041\better \\
    \midrule
    Small & AttnLRP & 90.6 $\pm$ 1.6\nomark & \textbf{67.92 $\pm$ .16}\nomark & 45.51 $\pm$ .11\nomark & 72.12 $\pm$ .25\nomark & 0.1301 $\pm$ .0027\nomark & 0.3819 $\pm$ .0041\nomark \\
     & + Softmax-IG & 47.5 $\pm$ 1.2\nomark & \textbf{67.92 $\pm$ .16}\nomark & \textbf{45.95 $\pm$ .12}\better & \textbf{73.57 $\pm$ .25}\better & \textbf{0.1170 $\pm$ .0025}\better & \textbf{0.4176 $\pm$ .0041}\better \\
     & + Bias-to-V & 41.3 $\pm$ 0.6\nomark & 63.06 $\pm$ .12\worse & 41.71 $\pm$ .09\worse & 71.39 $\pm$ .24\worse & 0.1423 $\pm$ .0029\worse & 0.3811 $\pm$ .0042\nomark \\
     & + Softmax-IG + Bias-to-V & 0.2 $\pm$ 0.0\nomark & 64.40 $\pm$ .12\worse & 43.21 $\pm$ .10\worse & 73.24 $\pm$ .24\better & 0.1303 $\pm$ .0028\nomark & \textbf{0.4184 $\pm$ .0042}\better \\
    \midrule
    Base & AttnLRP & 82.3 $\pm$ 0.9\nomark & 71.66 $\pm$ .19\nomark & 48.87 $\pm$ .15\nomark & 75.21 $\pm$ .26\nomark & 0.1308 $\pm$ .0025\nomark & \textbf{0.5317 $\pm$ .0039}\nomark \\
     & + Softmax-IG & 49.5 $\pm$ 0.9\nomark & \textbf{72.08 $\pm$ .19}\better & \textbf{49.73 $\pm$ .16}\better & \textbf{76.24 $\pm$ .26}\better & \textbf{0.1267 $\pm$ .0024}\better & \textbf{0.5354 $\pm$ .0038}\nomark \\
     & + Bias-to-V & 32.2 $\pm$ 0.4\nomark & 69.34 $\pm$ .18\worse & 46.80 $\pm$ .14\worse & 74.35 $\pm$ .25\worse & 0.1384 $\pm$ .0026\worse & 0.5233 $\pm$ .0039\worse \\
     & + Softmax-IG + Bias-to-V & 0.1 $\pm$ 0.0\nomark & 69.93 $\pm$ .18\worse & 47.76 $\pm$ .14\worse & 75.41 $\pm$ .26\nomark & 0.1336 $\pm$ .0025\worse & 0.5296 $\pm$ .0039\nomark \\
    \bottomrule
  \end{tabular}%
  }
\end{table*}

\begin{table*}[tp]
  \centering
  \small
  \caption{Segmentation AP of the seven ViTs (\%, ImageNet-S). Softmax-IG uses $M = 128$. Bold: best within 1SE among the four methods. \better/\worse: better/worse than AttnLRP by more than 1SE.}
  \label{tab:42_vits}
  \resizebox{\ifdim\width>\textwidth\textwidth\else\width\fi}{!}{%
  \begin{tabular}{@{}lccccccc@{}}
    \toprule
    Method & SigLIP & EVA2-S & DeiT3-H & ViT-L & CLIP-H & FlexiViT-L & BEiT2-L \\
    \midrule
    AttnLRP & 36.00 $\pm$ 0.30\nomark & 73.05 $\pm$ 0.24\nomark & 35.97 $\pm$ 0.33\nomark & 47.12 $\pm$ 0.33\nomark & 50.88 $\pm$ 0.29\nomark & 43.39 $\pm$ 0.36\nomark & \textbf{65.97 $\pm$ 0.28}\nomark \\
    + Softmax-IG & \textbf{39.15 $\pm$ 0.28}\better & \textbf{75.48 $\pm$ 0.23}\better & 37.78 $\pm$ 0.31\better & 48.32 $\pm$ 0.32\better & \textbf{51.92 $\pm$ 0.28}\better & 41.19 $\pm$ 0.35\worse & 63.00 $\pm$ 0.29\worse \\
    + Bias-to-V & 34.75 $\pm$ 0.31\worse & 68.74 $\pm$ 0.27\worse & 40.04 $\pm$ 0.33\better & 47.70 $\pm$ 0.33\better & 50.92 $\pm$ 0.29\nomark & \textbf{46.61 $\pm$ 0.34}\better & 60.05 $\pm$ 0.32\worse \\
    + Softmax-IG + Bias-to-V & 37.44 $\pm$ 0.31\better & 71.81 $\pm$ 0.26\worse & \textbf{42.64 $\pm$ 0.31}\better & \textbf{49.31 $\pm$ 0.32}\better & \textbf{52.00 $\pm$ 0.28}\better & 45.44 $\pm$ 0.34\better & 59.31 $\pm$ 0.32\worse \\
    \bottomrule
  \end{tabular}%
  }
\end{table*}

\begin{table*}[tp]
  \centering
  \small
  \caption{Change in segmentation-test scores from AttnLRP when Softmax-IG ($M = 128$) is applied to only one group (pt, DeiT). The scores of AttnLRP are in Table~\ref{tab:42_deit}. \better/\worse: better/worse than AttnLRP by more than 1SE.}
  \label{tab:45_bands}
  \resizebox{\ifdim\width>\textwidth\textwidth\else\width\fi}{!}{%
  \begin{tabular}{@{}llccccccccccc@{}}
    \toprule
    & & & \multicolumn{10}{c}{Group (maximum attention weight of the row)} \\
    \cmidrule(l){4-13}
    Model & Metric & All groups & $[0.0, 0.1)$ & $[0.1, 0.2)$ & $[0.2, 0.3)$ & $[0.3, 0.4)$ & $[0.4, 0.5)$ & $[0.5, 0.6)$ & $[0.6, 0.7)$ & $[0.7, 0.8)$ & $[0.8, 0.9)$ & $[0.9, 1.0]$ \\
    \midrule
    Tiny & pixAcc & $+$0.87\better & $-$0.23\worse & $-$0.41\worse & $+$0.15\nomark & $+$0.43\better & $+$0.37\better & $+$0.22\better & $+$0.13\nomark & $+$0.07\nomark & $-$0.02\nomark & $-$0.24\worse \\
     & mIoU & $+$1.28\better & $-$0.19\worse & $-$0.32\worse & $+$0.21\better & $+$0.49\better & $+$0.43\better & $+$0.25\better & $+$0.14\better & $+$0.08\nomark & $-$0.01\nomark & $-$0.19\worse \\
     & mAP & $+$1.40\better & $-$0.02\nomark & $-$0.13\nomark & $+$0.22\nomark & $+$0.42\better & $+$0.37\better & $+$0.22\nomark & $+$0.10\nomark & $+$0.06\nomark & $+$0.03\nomark & $-$0.11\nomark \\
    \midrule
    Small & pixAcc & $-$0.00\nomark & $+$0.31\better & $-$0.59\worse & $-$0.27\worse & $+$0.27\better & $+$0.29\better & $+$0.16\better & $+$0.13\nomark & $+$0.03\nomark & $-$0.02\nomark & $-$0.97\worse \\
     & mIoU & $+$0.44\better & $+$0.36\better & $-$0.52\worse & $-$0.21\worse & $+$0.28\better & $+$0.32\better & $+$0.19\better & $+$0.16\better & $+$0.05\nomark & $-$0.01\nomark & $-$0.83\worse \\
     & mAP & $+$1.45\better & $+$0.39\better & $-$0.05\nomark & $+$0.04\nomark & $+$0.26\better & $+$0.27\better & $+$0.20\nomark & $+$0.21\nomark & $+$0.10\nomark & $+$0.05\nomark & $-$0.42\worse \\
    \midrule
    Base & pixAcc & $+$0.42\better & $-$0.03\nomark & $+$0.00\nomark & $+$0.07\nomark & $+$0.08\nomark & $+$0.07\nomark & $+$0.05\nomark & $+$0.02\nomark & $+$0.02\nomark & $+$0.05\nomark & $-$0.04\nomark \\
     & mIoU & $+$0.86\better & $+$0.02\nomark & $+$0.08\nomark & $+$0.13\nomark & $+$0.13\nomark & $+$0.11\nomark & $+$0.08\nomark & $+$0.04\nomark & $+$0.02\nomark & $+$0.06\nomark & $+$0.04\nomark \\
     & mAP & $+$1.02\better & $-$0.02\nomark & $+$0.18\nomark & $+$0.23\nomark & $+$0.15\nomark & $+$0.12\nomark & $+$0.09\nomark & $+$0.03\nomark & $+$0.00\nomark & $+$0.04\nomark & $+$0.08\nomark \\
    \bottomrule
  \end{tabular}%
  }
\end{table*}

The segmentation-test scores nearly saturate at $M = 16$ (Fig.~\ref{fig:41_seg}; values in Appendix Table~\ref{tab:41_seg}): for all three sizes and all three metrics, the score at $M = 16$ is within 1SE of that at $M = 512$. Computation time grows roughly linearly with $M$ (Fig.~\ref{fig:41_cost_loss}, left): explaining one image takes 0.26--0.42\,s with AttnLRP, 0.29--0.44\,s at $M = 16$, and 0.41--0.58\,s at $M = 128$. The relevance loss caused by linearization error decreases roughly in inverse proportion to $M$ (Fig.~\ref{fig:41_cost_loss}, right): from 33--44\% at $M = 1$ to 0.14--0.20\% at $M = 128$. Since this loss is below 1\% at $M = 128$, we use $M = 128$ in the following experiments.

\subsection{Relevance Loss in Attention, Segmentation Test, and Perturbation Test with Bias-to-V}
\label{sec:exp_btv}

To answer Q2, we compared the four methods with $M = 128$ on the three DeiT models and evaluated the relevance loss in attention, the segmentation test, and the perturbation test. We used the same images as in Sec.~\ref{sec:exp_m} for the relevance loss and the segmentation test, and 5,000 ImageNet validation images for the perturbation test.

The relevance loss in attention of an image is
\begin{equation}
  \begin{gathered} L_{\mathrm{attn}} = 1 - \frac{1}{N}\sum_{j=1}^{N} w_j\,\frac{\sum_i R(x_{ji}) + \beta_j}{\sum_k y_{jk}c_{jk}}, \\ \beta_j = \begin{cases} \sum_k b_{jk}c_{jk} & \text{(with Bias-to-V)}, \\ 0 & \text{(without Bias-to-V)}, \end{cases} \end{gathered}
  \label{eq:loss_attn}
\end{equation}
with the same $N$ and $w_j$ as in Eq.~\eqref{eq:loss_lin}. In the fraction, $\sum_i R(x_{ji})$ is the part of the relevance passed to the softmax output that is passed to the logits, and $\beta_j$ is the part that Bias-to-V passes to the value, i.e., the relevance of the structural bias. Thus $L_{\mathrm{attn}}$ is the share of the relevance lost in attention over all rows of softmax. We average $L_{\mathrm{attn}}$ over the 200 images.

The perturbation test~\cite{chefer2021transformer} measures how much the pixels with high relevance support the model's prediction. We delete pixels in descending (positive) or ascending (negative) order of relevance, from 10\% to 90\% of the image, and report the area under the accuracy curve (positive $\downarrow$, negative $\uparrow$). The segmentation and perturbation tests follow PA-LRP~\cite{bakish2025palrp}. Appendix~\ref{sec:app_impl} details the implementation and the image selection.

Using both Softmax-IG ($M = 128$) and Bias-to-V reduces the relevance loss in attention to almost zero (Table~\ref{tab:42_deit}): 82--91\% for AttnLRP, 47--54\% for AttnLRP + Softmax-IG ($M = 128$), 32--41\% for AttnLRP + Bias-to-V, and 0.1--0.2\% for AttnLRP + Softmax-IG ($M = 128$) + Bias-to-V. Softmax-IG ($M = 128$) reduces the relevance loss caused by linearization error to 0.14--0.20\% (Sec.~\ref{sec:exp_m}), and Bias-to-V passes the relevance that would flow into the structural bias to the value.

Adding Bias-to-V degrades the segmentation test (Table~\ref{tab:42_deit}): whether added to AttnLRP or to AttnLRP + Softmax-IG ($M = 128$), it degrades all nine values. Adding Bias-to-V also degrades the perturbation test (Table~\ref{tab:42_deit}): it degrades 4 of 6 values when added to AttnLRP and 5 of 6 when added to AttnLRP + Softmax-IG ($M = 128$), and the rest are within 1SE.

\subsection{Explanation Performance on ViTs}
\label{sec:exp_vit}

To answer Q3 for ViTs, we compared each method with AttnLRP on ten ViTs: the three DeiT models, for which we used the results of Sec.~\ref{sec:exp_btv}, and seven other ViTs: SigLIP~\cite{zhai2023siglip}, EVA2-S~\cite{fang2024eva02}, DeiT3-H~\cite{touvron2022deit3}, ViT-L~\cite{dosovitskiy2021vit,steiner2022augreg}, CLIP-H~\cite{radford2021clip,cherti2023openclip}, FlexiViT-L~\cite{beyer2023flexivit}, and BEiT2-L~\cite{peng2022beitv2}.

For the seven ViTs, we used the ImageNet-S~\cite{gao2022imagenets} validation images in which an object covers at least 5\% of the image after the model's preprocessing, and measured segmentation AP. Segmentation AP is a metric of the segmentation test, like mAP in Sec.~\ref{sec:exp_m} ($\uparrow$). These data and metric follow LibraGrad~\cite{mehri2025libragrad}. Appendix~\ref{sec:app_impl} details the implementation and the image selection.

On the seven ViTs (Table~\ref{tab:42_vits}), AttnLRP + Softmax-IG ($M = 128$) improves segmentation AP on 5 and degrades it on 2. AttnLRP + Bias-to-V degrades it on 3, improves it on 3, and neither on 1. AttnLRP + Softmax-IG ($M = 128$) + Bias-to-V improves it on 5 and degrades it on 2.

Combined with the three DeiT models (Sec.~\ref{sec:exp_btv}), AttnLRP + Softmax-IG ($M = 128$) improves explanation performance on 8 of 10 ViTs and degrades it on 2. AttnLRP + Bias-to-V degrades it on 6 of 10, improves it on 3, and neither on 1. AttnLRP + Softmax-IG ($M = 128$) + Bias-to-V improves it on only 5 of 10 and degrades it on 5.

\subsection{Effect of Softmax-IG (\texorpdfstring{$M = 128$}{M = 128}) by Attention Concentration}
\label{sec:exp_bands}

To answer Q4, we split all softmax rows (all layers and heads) into ten groups by the maximum attention weight of the row:
\begin{equation}
  G_i = \{\, j : \max_k y_{jk} \in [i, i+0.1) \,\}, \quad i = 0, 0.1, \dots, 0.9,
  \label{eq:groups}
\end{equation}
where the last group $G_{0.9}$ also includes $\max_k y_{jk} = 1$. We applied Softmax-IG ($M = 128$) only to the rows of one group and the softmax rule of AttnLRP to the other rows, and ran the segmentation test on the three DeiT models (the same data and metrics as in Sec.~\ref{sec:exp_m}).

For Tiny and Small, improvements concentrate in the groups around 0.3--0.5, while the most concentrated group $[0.9, 1.0]$ degrades (Table~\ref{tab:45_bands}). For Base, all groups are within 1SE. The sum of the per-group effects does not reach the effect of applying Softmax-IG ($M = 128$) to all groups: for DeiT-Tiny mIoU, the sum over the groups is $+0.89$, whereas applying it to all groups gives $+1.28$.

\providecommand{\better}{\,\textcolor{blue}{\scalebox{0.7}{$\blacktriangle$}}}
\providecommand{\worse}{\,\textcolor{red}{\scalebox{0.7}{$\blacktriangledown$}}}
\providecommand{\nomark}{\,\phantom{\scalebox{0.7}{$\blacktriangle$}}}

\section{Discussion}
\label{sec:discussion}

Softmax-IG ($M = 128$) reduced the relevance loss caused by linearization error to 0.14--0.20\% on DeiT and improved explanation performance over AttnLRP on 8 of 10 ViTs and 6 of 9 LLMs (Secs.~\ref{sec:exp_m} and~\ref{sec:exp_vit}; Appendix~\ref{sec:app_llm}). The results suggest that Softmax-IG is effective not only for reducing the relevance loss but also for improving explanation performance. The relevance loss caused by linearization error decreases as $O(1/M)$ with the right Riemann sum (Sec.~\ref{sec:exp_m}). Numerical integration that converges faster, such as the trapezoidal rule or Gaussian quadrature, may reach the same loss with a smaller $M$ and a lower computational cost.

Bias-to-V eliminates the relevance loss caused by structural bias but degraded explanation performance over AttnLRP on 6 of 10 ViTs and 5 of 9 LLMs (Secs.~\ref{sec:exp_btv} and~\ref{sec:exp_vit}; Appendix~\ref{sec:app_llm}). The reason is likely that Bias-to-V spreads relevance to the background. On DeiT, adding Bias-to-V multiplied the total relevance in the foreground by 1.45--1.73 and that in the background by 1.86--2.52, raising the share of the background from 44--51\% to 48--58\% (means over 4,276 images; standard errors at most 0.01 and 0.3 points, respectively). The segmentation-test scores dropped more in images where the background gain exceeded the foreground gain more (Spearman's $\rho$: pixAcc $-0.82$ to $-0.85$, mIoU $-0.83$ to $-0.85$, mAP $-0.59$ to $-0.65$; Appendix Fig.~\ref{fig:app_btv_scatter}). This spreading may be explained by a property of Bias-to-V: it gives the relevance of the structural bias to all values equally (weight $1/n$), regardless of how much the value of each token contributes to the attention output.

This degradation may, however, reflect a limitation of the tests for explanation performance rather than an error of the explanation. When people judge what an image shows, they look over the whole image even after finding the object, and become confident in their answer only after confirming that no other candidate exists. Some relevance in the background may thus reflect such confirmation by the model, i.e., part of its actual behavior. The segmentation test, which measures how well relevance overlaps the object region, however, counts this behavior as an error. The tests for explanation performance themselves may need to be improved.

With AttnLRP + Softmax-IG ($M = 128$) + Bias-to-V, the relevance loss in attention became 0.1--0.2\% on DeiT, but explanation performance did not always improve over AttnLRP (Secs.~\ref{sec:exp_btv} and~\ref{sec:exp_vit}; Appendix~\ref{sec:app_llm}). CP-LRP~\cite{ali2022xai,achtibat2024attnlrp} also conserves the total relevance in Transformers, though it does not distribute relevance to the query and key, and the two methods showed different strengths by domain (Appendix~\ref{sec:app_cplrp}): CP-LRP was better on 9 of 10 ViTs, whereas AttnLRP + Softmax-IG ($M = 128$) + Bias-to-V was better on 4 of 9 LLMs (CP-LRP was better on 2). Even when the relevance loss is eliminated by a numerically stable rule that naturally extends the existing rules, explanation performance does not necessarily improve. The next challenge is a way of distributing relevance that conserves the total relevance in attention and improves explanation performance on ViTs and LLMs.

Softmax-IG ($M = 128$) improved all three segmentation-test metrics on both DeiT-Tiny and DeiT-Small only when applied to the rows whose maximum attention weight is 0.3--0.5 (Sec.~\ref{sec:exp_bands}). In the rows concentrated on one key (maximum weight of 0.9 or more), explanation performance tended to degrade. The sum of the per-group effects did not reach the effect of applying Softmax-IG to all groups ($+0.89$ vs.\ $+1.28$ in mIoU on DeiT-Tiny), likely because the groups interact across layers.

\providecommand{\better}{\,\textcolor{blue}{\scalebox{0.7}{$\blacktriangle$}}}
\providecommand{\worse}{\,\textcolor{red}{\scalebox{0.7}{$\blacktriangledown$}}}
\providecommand{\nomark}{\,\phantom{\scalebox{0.7}{$\blacktriangle$}}}

\section{Conclusion}
\label{sec:conclusion}

In AttnLRP, apart from the small constants added to denominators to prevent division by zero, the total relevance is lost only in attention, the only component in which part of the relevance passes to neither the inputs nor learned parameters. Prior work hypothesized that the softmax rule of AttnLRP introduces at least two types of error: linearization error and structural bias~\cite{you2025lrpvsloo}. We proposed a rule for each: Softmax-IG, which generalizes the softmax rule of AttnLRP with Integrated Gradients and eliminates linearization error, and Bias-to-V, which routes the relevance of the structural bias to the value. We showed theoretically that using both together eliminates the relevance loss in attention and thus conserves the total relevance in Transformers, apart from these small constants.

In our experiments, AttnLRP + Softmax-IG ($M = 128$) improved explanation performance over AttnLRP in many evaluations, whereas AttnLRP + Bias-to-V degraded it in many evaluations. AttnLRP + Softmax-IG ($M = 128$) + Bias-to-V reduced the relevance loss in attention to almost zero but did not consistently improve explanation performance.

Two directions of future work remain. First, the methods for evaluating explanation performance may be incomplete, and research that improves them is needed. The segmentation test counts relevance in the background as an error, but part of it may reflect how the model confirms that no other candidate exists, as people do when they look over the whole image (Sec.~\ref{sec:discussion}). Second, this work built on AttnLRP, but other ways of distributing relevance that conserve the total relevance in attention may exist; a comprehensive comparison of such methods is a promising direction for future work.

\clearpage
\section*{LLM Usage Statement}
We used LLM-based tools in this work.
Claude (Anthropic), used through the agentic coding tool Claude Code, implemented and ran experiment code under the authors' direction, generated figures and tables from the measured results, and drafted and edited text, including translating the authors' Japanese manuscript into English.
Codex (OpenAI), Gemini (Google), and Claude were used to obtain reviewer-style feedback on drafts and to check related work.
The authors designed the research, decided the hypotheses, experiments, and claims, verified all results, citations, and text, and take full responsibility for the content.

{\small
\bibliographystyle{ieeenat_fullname}
\bibliography{main}

\begin{thebibliography}{43}
\providecommand{\natexlab}[1]{#1}
\providecommand{\url}[1]{\texttt{#1}}
\expandafter\ifx\csname urlstyle\endcsname\relax
  \providecommand{\doi}[1]{doi: #1}\else
  \providecommand{\doi}{doi: \begingroup \urlstyle{rm}\Url}\fi

\bibitem[Abnar and Zuidema(2020)]{abnar2020rollout}
Samira Abnar and Willem Zuidema.
\newblock Quantifying attention flow in transformers.
\newblock In \emph{Proceedings of the 58th Annual Meeting of the Association
  for Computational Linguistics}, pages 4190--4197, Online, 2020. Association
  for Computational Linguistics.

\bibitem[Achtibat et~al.(2024)Achtibat, Hatefi, Dreyer, Jain, Wiegand,
  Lapuschkin, and Samek]{achtibat2024attnlrp}
Reduan Achtibat, Sayed Mohammad~Vakilzadeh Hatefi, Maximilian Dreyer, Aakriti
  Jain, Thomas Wiegand, Sebastian Lapuschkin, and Wojciech Samek.
\newblock {AttnLRP}: Attention-aware layer-wise relevance propagation for
  transformers.
\newblock In \emph{International Conference on Machine Learning}, pages
  135--168. PMLR, 2024.

\bibitem[Ali et~al.(2022)Ali, Schnake, Eberle, Montavon, M{\"u}ller, and
  Wolf]{ali2022xai}
Ameen Ali, Thomas Schnake, Oliver Eberle, Gr{\'e}goire Montavon, Klaus-Robert
  M{\"u}ller, and Lior Wolf.
\newblock {{XAI}} for transformers: Better explanations through
  conservative propagation.
\newblock In \emph{International Conference on Machine Learning}, pages
  435--451. PMLR, 2022.

\bibitem[Amann et~al.(2020)Amann, Blasimme, Vayena, Frey, and
  Madai]{amann2020explainability}
Julia Amann, Alessandro Blasimme, Effy Vayena, Dietmar Frey, and Vince~I.
  Madai.
\newblock Explainability for artificial intelligence in healthcare: A
  multidisciplinary perspective.
\newblock \emph{BMC Medical Informatics and Decision Making}, 20\penalty0
  (1):\penalty0 310, 2020.

\bibitem[Ba et~al.(2016)Ba, Kiros, and Hinton]{ba2016layernorm}
Jimmy~Lei Ba, Jamie~Ryan Kiros, and Geoffrey~E. Hinton.
\newblock Layer normalization.
\newblock \emph{arXiv preprint arXiv:1607.06450}, 2016.

\bibitem[Bach et~al.(2015)Bach, Binder, Montavon, Klauschen, M{\"u}ller, and
  Samek]{bach2015lrp}
Sebastian Bach, Alexander Binder, Gr{\'e}goire Montavon, Frederick Klauschen,
  Klaus-Robert M{\"u}ller, and Wojciech Samek.
\newblock On pixel-wise explanations for non-linear classifier decisions by
  layer-wise relevance propagation.
\newblock \emph{PLOS ONE}, 10\penalty0 (7):\penalty0 e0130140, 2015.

\bibitem[Bakish et~al.(2025)Bakish, Zimerman, Chefer, and
  Wolf]{bakish2025palrp}
Yarden Bakish, Itamar Zimerman, Hila Chefer, and Lior Wolf.
\newblock Revisiting {LRP}: Positional attribution as the missing ingredient
  for transformer explainability.
\newblock \emph{Advances in Neural Information Processing Systems}, 38, 2025.

\bibitem[Beyer et~al.(2023)Beyer, Izmailov, Kolesnikov, Caron, Kornblith, Zhai,
  Minderer, Tschannen, Alabdulmohsin, and Pavetic]{beyer2023flexivit}
Lucas Beyer, Pavel Izmailov, Alexander Kolesnikov, Mathilde Caron, Simon
  Kornblith, Xiaohua Zhai, Matthias Minderer, Michael Tschannen, Ibrahim
  Alabdulmohsin, and Filip Pavetic.
\newblock {FlexiViT}: One model for all patch sizes.
\newblock In \emph{Proceedings of the IEEE/CVF Conference on Computer Vision
  and Pattern Recognition}, pages 14496--14506, 2023.

\bibitem[Brohan et~al.(2023)Brohan, Brown, Carbajal, Chebotar, Chen,
  Choromanski, Ding, Driess, Dubey, Finn, et~al.]{zitkovich2023rt2}
Anthony Brohan, Noah Brown, Justice Carbajal, Yevgen Chebotar, Xi Chen,
  Krzysztof Choromanski, Tianli Ding, Danny Driess, Avinava Dubey, Chelsea
  Finn, et~al.
\newblock {RT-2}: Vision-language-action models transfer web knowledge to
  robotic control.
\newblock In \emph{CoRL}, 2023.

\bibitem[Chefer et~al.(2021)Chefer, Gur, and Wolf]{chefer2021transformer}
Hila Chefer, Shir Gur, and Lior Wolf.
\newblock Transformer interpretability beyond attention visualization.
\newblock In \emph{Proceedings of the IEEE/CVF Conference on Computer Vision
  and Pattern Recognition}, pages 782--791, 2021.

\bibitem[Cherti et~al.(2023)Cherti, Beaumont, Wightman, Wortsman, Ilharco,
  Gordon, Schuhmann, Schmidt, and Jitsev]{cherti2023openclip}
Mehdi Cherti, Romain Beaumont, Ross Wightman, Mitchell Wortsman, Gabriel
  Ilharco, Cade Gordon, Christoph Schuhmann, Ludwig Schmidt, and Jenia Jitsev.
\newblock Reproducible scaling laws for contrastive language-image learning.
\newblock In \emph{Proceedings of the IEEE/CVF Conference on Computer Vision
  and Pattern Recognition}, pages 2818--2829, 2023.

\bibitem[Clark et~al.(2018)Clark, Cowhey, Etzioni, Khot, Sabharwal, Schoenick,
  and Tafjord]{clark2018arc}
Peter Clark, Isaac Cowhey, Oren Etzioni, Tushar Khot, Ashish Sabharwal, Carissa
  Schoenick, and Oyvind Tafjord.
\newblock Think you have solved question answering? {{T}}ry {ARC},
  the {AI2} reasoning challenge.
\newblock \emph{arXiv preprint arXiv:1803.05457}, 2018.

\bibitem[DeGrave et~al.(2021)DeGrave, Janizek, and Lee]{degrave2021covid}
Alex~J. DeGrave, Joseph~D. Janizek, and Su-In Lee.
\newblock {AI} for radiographic {COVID-19} detection selects shortcuts over
  signal.
\newblock \emph{Nature Machine Intelligence}, 3\penalty0 (7):\penalty0
  610--619, 2021.

\bibitem[Dosovitskiy et~al.(2021)Dosovitskiy, Beyer, Kolesnikov, Weissenborn,
  Zhai, Unterthiner, Dehghani, Minderer, Heigold, Gelly, Uszkoreit, and
  Houlsby]{dosovitskiy2021vit}
Alexey Dosovitskiy, Lucas Beyer, Alexander Kolesnikov, Dirk Weissenborn,
  Xiaohua Zhai, Thomas Unterthiner, Mostafa Dehghani, Matthias Minderer, Georg
  Heigold, Sylvain Gelly, Jakob Uszkoreit, and Neil Houlsby.
\newblock An image is worth 16x16 words: Transformers for image recognition at
  scale.
\newblock In \emph{International Conference on Learning Representations}, 2021.

\bibitem[Fang et~al.(2024)Fang, Sun, Wang, Huang, Wang, and Cao]{fang2024eva02}
Yuxin Fang, Quan Sun, Xinggang Wang, Tiejun Huang, Xinlong Wang, and Yue Cao.
\newblock {EVA-02}: A visual representation for neon genesis.
\newblock \emph{Image and Vision Computing}, 149:\penalty0 105171, 2024.

\bibitem[Franco et~al.(2026)Franco, Tassis, Rohr, and
  Crovella]{franco2026accpp}
Gabriel Franco, Lucas~M. Tassis, Azalea Rohr, and Mark Crovella.
\newblock Finding interpretable prompt-specific circuits in language models.
\newblock \emph{Advances in Neural Information Processing Systems}, 2026.

\bibitem[Gao et~al.(2023)Gao, Li, Yang, Cheng, Han, and Torr]{gao2022imagenets}
Shanghua Gao, Zhong-Yu Li, Ming-Hsuan Yang, Ming-Ming Cheng, Junwei Han, and
  Philip Torr.
\newblock Large-scale unsupervised semantic segmentation.
\newblock \emph{IEEE Transactions on Pattern Analysis and Machine
  Intelligence}, 45\penalty0 (6):\penalty0 7457--7476, 2023.

\bibitem[Geirhos et~al.(2020)Geirhos, Jacobsen, Michaelis, Zemel, Brendel,
  Bethge, and Wichmann]{geirhos2020shortcut}
Robert Geirhos, J{\"o}rn-Henrik Jacobsen, Claudio Michaelis, Richard Zemel,
  Wieland Brendel, Matthias Bethge, and Felix~A. Wichmann.
\newblock Shortcut learning in deep neural networks.
\newblock \emph{Nature Machine Intelligence}, 2\penalty0 (11):\penalty0
  665--673, 2020.

\bibitem[{Gemma Team} et~al.(2025){Gemma Team}, Kamath, Ferret, Pathak,
  Vieillard, Merhej, Perrin, Matejovicova, Ram{\'e}, Rivi{\`e}re,
  et~al.]{gemma3}
{Gemma Team}, Aishwarya Kamath, Johan Ferret, Shreya Pathak, Nino Vieillard,
  Ramona Merhej, Sarah Perrin, Tatiana Matejovicova, Alexandre Ram{\'e},
  Morgane Rivi{\`e}re, et~al.
\newblock {Gemma 3} technical report.
\newblock \emph{arXiv preprint arXiv:2503.19786}, 2025.

\bibitem[Guillaumin et~al.(2014)Guillaumin, K{\"u}ttel, and
  Ferrari]{guillaumin2014imagenet}
Matthieu Guillaumin, Daniel K{\"u}ttel, and Vittorio Ferrari.
\newblock {{ImageNet}} auto-annotation with segmentation propagation.
\newblock \emph{International Journal of Computer Vision}, 110\penalty0
  (3):\penalty0 328--348, 2014.

\bibitem[Kim et~al.(2024)Kim, Pertsch, Karamcheti, Xiao, Balakrishna, Nair,
  Rafailov, Foster, Sanketi, Vuong, Kollar, Burchfiel, Tedrake, Sadigh, Levine,
  Liang, and Finn]{kim2024openvla}
Moo~Jin Kim, Karl Pertsch, Siddharth Karamcheti, Ted Xiao, Ashwin Balakrishna,
  Suraj Nair, Rafael Rafailov, Ethan Foster, Pannag Sanketi, Quan Vuong, Thomas
  Kollar, Benjamin Burchfiel, Russ Tedrake, Dorsa Sadigh, Sergey Levine, Percy
  Liang, and Chelsea Finn.
\newblock {OpenVLA}: An open-source vision-language-action model.
\newblock In \emph{CoRL}, 2024.

\bibitem[Lapuschkin et~al.(2016)Lapuschkin, Binder, Montavon, M{\"u}ller, and
  Samek]{lapuschkin2016analyzing}
Sebastian Lapuschkin, Alexander Binder, Gr{\'e}goire Montavon, Klaus-Robert
  M{\"u}ller, and Wojciech Samek.
\newblock Analyzing classifiers: {F}isher vectors and deep neural networks.
\newblock In \emph{Proceedings of the IEEE Conference on Computer Vision and
  Pattern Recognition}, pages 2912--2920, 2016.

\bibitem[Lapuschkin et~al.(2019)Lapuschkin, W{\"a}ldchen, Binder, Montavon,
  Samek, and M{\"u}ller]{lapuschkin2019unmasking}
Sebastian Lapuschkin, Stephan W{\"a}ldchen, Alexander Binder, Gr{\'e}goire
  Montavon, Wojciech Samek, and Klaus-Robert M{\"u}ller.
\newblock Unmasking {Clever Hans} predictors and assessing what machines really
  learn.
\newblock \emph{Nature Communications}, 10\penalty0 (1):\penalty0 1096,
  2019.

\bibitem[Lundberg and Lee(2017)]{lundberg2017shap}
Scott~M. Lundberg and Su-In Lee.
\newblock A unified approach to interpreting model predictions.
\newblock \emph{Advances in Neural Information Processing Systems}, 30, 2017.

\bibitem[Mehri et~al.(2025)Mehri, Baghshah, and Pilehvar]{mehri2025libragrad}
Faridoun Mehri, Mahdieh~Soleymani Baghshah, and Mohammad~Taher Pilehvar.
\newblock {LibraGrad}: Balancing gradient flow for {universally
  better} vision transformer {attributions}.
\newblock In \emph{Proceedings of the IEEE/CVF Conference on Computer Vision
  and Pattern Recognition}, pages 67--78, 2025.

\bibitem[Montavon et~al.(2017)Montavon, Lapuschkin, Binder, Samek, and
  M{\"u}ller]{montavon2017dtd}
Gr{\'e}goire Montavon, Sebastian Lapuschkin, Alexander Binder, Wojciech Samek,
  and Klaus-Robert M{\"u}ller.
\newblock Explaining nonlinear classification decisions with deep
  {{T}}aylor decomposition.
\newblock \emph{Pattern Recognition}, 65:\penalty0 211--222, 2017.

\bibitem[Peng et~al.(2022)Peng, Dong, Bao, Ye, and Wei]{peng2022beitv2}
Zhiliang Peng, Li Dong, Hangbo Bao, Qixiang Ye, and Furu Wei.
\newblock {BEiT v2}: Masked image modeling with vector-quantized visual
  tokenizers.
\newblock \emph{arXiv preprint arXiv:2208.06366}, 2022.

\bibitem[Radford et~al.(2021)Radford, Kim, Hallacy, Ramesh, Goh, Agarwal,
  Sastry, Askell, Mishkin, Clark, et~al.]{radford2021clip}
Alec Radford, Jong~Wook Kim, Chris Hallacy, Aditya Ramesh, Gabriel Goh,
  Sandhini Agarwal, Girish Sastry, Amanda Askell, Pamela Mishkin, Jack Clark,
  et~al.
\newblock Learning transferable visual models from natural language
  supervision.
\newblock In \emph{International Conference on Machine Learning}, pages
  8748--8763. PMLR, 2021.

\bibitem[Russakovsky et~al.(2015)Russakovsky, Deng, Su, Krause, Satheesh, Ma,
  Huang, Karpathy, Khosla, Bernstein, et~al.]{russakovsky2015ilsvrc}
Olga Russakovsky, Jia Deng, Hao Su, Jonathan Krause, Sanjeev Satheesh, Sean Ma,
  Zhiheng Huang, Andrej Karpathy, Aditya Khosla, Michael Bernstein, et~al.
\newblock {ImageNet} large scale visual recognition challenge.
\newblock \emph{International Journal of Computer Vision}, 115\penalty0
  (3):\penalty0 211--252, 2015.

\bibitem[Shamshad et~al.(2023)Shamshad, Khan, Zamir, Khan, Hayat, Khan, and
  Fu]{shamshad2023medical}
Fahad Shamshad, Salman Khan, Syed~Waqas Zamir, Muhammad~Haris Khan, Munawar
  Hayat, Fahad~Shahbaz Khan, and Huazhu Fu.
\newblock Transformers in medical imaging: A survey.
\newblock \emph{Medical Image Analysis}, 88:\penalty0 102802, 2023.

\bibitem[Shrikumar et~al.(2016)Shrikumar, Greenside, Shcherbina, and
  Kundaje]{shrikumar2016notjust}
Avanti Shrikumar, Peyton Greenside, Anna Shcherbina, and Anshul Kundaje.
\newblock Not just a black box: Learning important features through propagating
  activation differences.
\newblock \emph{arXiv preprint arXiv:1605.01713}, 2016.

\bibitem[Steiner et~al.(2022)Steiner, Kolesnikov, Zhai, Wightman, Uszkoreit,
  and Beyer]{steiner2022augreg}
Andreas Steiner, Alexander Kolesnikov, Xiaohua Zhai, Ross Wightman, Jakob
  Uszkoreit, and Lucas Beyer.
\newblock How to train your {ViT}? {{D}}ata, augmentation, and
  regularization in vision transformers.
\newblock \emph{Transactions on Machine Learning Research}, 2022.

\bibitem[Sundararajan et~al.(2017)Sundararajan, Taly, and
  Yan]{sundararajan2017ig}
Mukund Sundararajan, Ankur Taly, and Qiqi Yan.
\newblock Axiomatic attribution for deep networks.
\newblock In \emph{International Conference on Machine Learning}, pages
  3319--3328. PMLR, 2017.

\bibitem[Tonekaboni et~al.(2019)Tonekaboni, Joshi, McCradden, and
  Goldenberg]{tonekaboni2019clinicians}
Sana Tonekaboni, Shalmali Joshi, Melissa~D. McCradden, and Anna Goldenberg.
\newblock What clinicians want: Contextualizing explainable machine learning
  for clinical end use.
\newblock In \emph{Machine Learning for Healthcare Conference}, pages 359--380,
  2019.

\bibitem[Touvron et~al.(2021)Touvron, Cord, Douze, Massa, Sablayrolles, and
  J{\'e}gou]{touvron2021deit}
Hugo Touvron, Matthieu Cord, Matthijs Douze, Francisco Massa, Alexandre
  Sablayrolles, and Herv{\'e} J{\'e}gou.
\newblock Training data-efficient image transformers \& distillation through
  attention.
\newblock In \emph{International Conference on Machine Learning}, pages
  10347--10357. PMLR, 2021.

\bibitem[Touvron et~al.(2022)Touvron, Cord, and J{\'e}gou]{touvron2022deit3}
Hugo Touvron, Matthieu Cord, and Herv{\'e} J{\'e}gou.
\newblock {DeiT III}: Revenge of the {ViT}.
\newblock In \emph{ECCV}, 2022.

\bibitem[Voita et~al.(2021)Voita, Sennrich, and Titov]{voita2021analyzing}
Elena Voita, Rico Sennrich, and Ivan Titov.
\newblock Analyzing the source and target contributions to predictions in
  neural machine translation.
\newblock In \emph{Proceedings of the 59th Annual Meeting of the Association
  for Computational Linguistics and the 11th International Joint Conference on
  Natural Language Processing (Volume 1: Long Papers)}, pages
  1126--1140, 2021.

\bibitem[Yang et~al.(2024)Yang, Yang, Zhang, Hui, Zheng, Yu, Li, Liu, Huang,
  Wei, et~al.]{qwen25}
An Yang, Baosong Yang, Beichen Zhang, Binyuan Hui, Bo Zheng, Bowen Yu,
  Chengyuan Li, Dayiheng Liu, Fei Huang, Haoran Wei, et~al.
\newblock {Qwen2.5} technical report.
\newblock \emph{arXiv preprint arXiv:2412.15115}, 2024.

\bibitem[Yang et~al.(2025)Yang, Li, Yang, Zhang, Hui, Zheng, Yu, Gao, Huang,
  Lv, et~al.]{qwen3}
An Yang, Anfeng Li, Baosong Yang, Beichen Zhang, Binyuan Hui, Bo Zheng, Bowen
  Yu, Chang Gao, Chengen Huang, Chenxu Lv, et~al.
\newblock {Qwen3} technical report.
\newblock \emph{arXiv preprint arXiv:2505.09388}, 2025.

\bibitem[You et~al.(2025)You, Zeng, Tsai, Yamada, and Zhao]{you2025lrpvsloo}
Weiqiu You, Siqi Zeng, Yao-Hung~Hubert Tsai, Makoto Yamada, and Han Zhao.
\newblock When {LRP} diverges from leave-one-out in transformers.
\newblock In \emph{Proceedings of the 8th BlackboxNLP Workshop:
  Analyzing and Interpreting Neural Networks for NLP}, pages
  176--188, 2025.

\bibitem[Zhai et~al.(2023)Zhai, Mustafa, Kolesnikov, and Beyer]{zhai2023siglip}
Xiaohua Zhai, Basil Mustafa, Alexander Kolesnikov, and Lucas Beyer.
\newblock Sigmoid loss for language image pre-training.
\newblock In \emph{Proceedings of the IEEE/CVF International Conference on
  Computer Vision}, pages 11975--11986, 2023.

\bibitem[Zhang and Sennrich(2019)]{zhang2019rmsnorm}
Biao Zhang and Rico Sennrich.
\newblock Root mean square layer normalization.
\newblock \emph{Advances in Neural Information Processing Systems}, 32, 2019.

\bibitem[Zimerman et~al.(2025)Zimerman, Ali, and Wolf]{zimerman2025explaining}
Itamar Zimerman, Ameen Ali, and Lior Wolf.
\newblock Explaining modern gated-linear {RNN}s via a unified implicit
  attention formulation.
\newblock In \emph{International Conference on Learning Representations}, 2025.

\end{thebibliography}
}
\clearpage
\renewcommand{\thefigure}{S\arabic{figure}}
\renewcommand{\thetable}{S\arabic{table}}
\renewcommand{\theequation}{S\arabic{equation}}
\renewcommand{\theHfigure}{S\arabic{figure}}
\renewcommand{\theHtable}{S\arabic{table}}
\renewcommand{\theHequation}{S\arabic{equation}}
\setcounter{figure}{0}
\setcounter{table}{0}
\setcounter{equation}{0}
\raggedbottom
\renewcommand{\floatpagefraction}{0.5}
\renewcommand{\dblfloatpagefraction}{0.5}
\makeatletter\setlength{\@fptop}{0pt}\makeatother
\maketitlesupplementary
\appendix
\providecommand{\better}{\,\textcolor{blue}{\scalebox{0.7}{$\blacktriangle$}}}
\providecommand{\worse}{\,\textcolor{red}{\scalebox{0.7}{$\blacktriangledown$}}}
\providecommand{\nomark}{\,\phantom{\scalebox{0.7}{$\blacktriangle$}}}

\section{Non-Viability of Extending Softmax-IG to Other Nonlinear Functions}
\label{sec:app_norm}

Besides attention, the ViTs and LLMs in this paper contain three kinds of nonlinear functions: single-input single-output functions such as GELU and SiLU; the element-wise product of two inputs in gated MLPs (SwiGLU and GeGLU); and $n$-input $n$-output functions such as LayerNorm~\cite{ba2016layernorm} and RMSNorm~\cite{zhang2019rmsnorm}. In this section, we explain why we did not newly apply the approach of Softmax-IG (Eq.~\eqref{eq:softmax_ig}) to them. For the first two, the approach gives the same rule as AttnLRP, so there is no room to extend it. For LayerNorm and RMSNorm, the approach makes the relevance depend on $\epsilon$ and diverge as $\epsilon \to 0$, so we did not adopt it.

Let $y_i = f(x_i)$ be a single-input single-output function with $f(0) = 0$, which GELU and SiLU satisfy. Following Softmax-IG (Eq.~\eqref{eq:softmax_ig}), the relevance of $x_i$ is written as
\[
  R(x_i) = x_i \left[\int_0^1 f'(\alpha x_i)\,d\alpha\right] \frac{R(y_i)}{y_i}.
\]
By the completeness of Integrated Gradients, $x_i \int_0^1 f'(\alpha x_i)\,d\alpha = f(x_i) - f(0) = y_i$, so $R(x_i) = R(y_i)$. AttnLRP already applies this identity rule~\cite{achtibat2024attnlrp}, $R(x_i) = R(y_i)$, to GELU and SiLU, so there is no room to newly extend Softmax-IG to them.

For the element-wise product $y_i = u_i v_i$ of a gated MLP, following Softmax-IG, the relevance of $u_i$ is written as
\[
  R(u_i) = u_i \left[\int_0^1 \alpha v_i\,d\alpha\right] \frac{R(y_i)}{y_i} = \frac{u_i v_i}{2}\cdot\frac{R(y_i)}{u_i v_i} = \frac{R(y_i)}{2},
\]
where $\partial y_i/\partial u_i(\alpha u_i, \alpha v_i) = \alpha v_i$. Likewise, the relevance of $v_i$ is
\[
  R(v_i) = v_i \left[\int_0^1 \alpha u_i\,d\alpha\right] \frac{R(y_i)}{y_i} = \frac{R(y_i)}{2}.
\]
This distribution already coincides with the uniform rule that AttnLRP applies to element-wise products~\cite[Prop.~3.2]{achtibat2024attnlrp}, so there is again no room to newly extend Softmax-IG.

LayerNorm and RMSNorm are defined as
\[
  \begin{gathered} \mathrm{LayerNorm}(\mathbf x)_k = \frac{x_k - \mu}{\sqrt{\sigma^2 + \epsilon}}, \\[4pt] \mathrm{RMSNorm}(\mathbf x)_k = \frac{x_k}{\sqrt{r^2 + \epsilon}}, \end{gathered}
\]
where
\[
  \begin{gathered} \mu = \frac{1}{n}\sum_{m=1}^{n} x_m, \quad \sigma^2 = \frac{1}{n}\sum_{m=1}^{n} (x_m - \mu)^2, \\ r^2 = \frac{1}{n}\sum_{m=1}^{n} x_m^2, \end{gathered}
\]
and $\epsilon$ is a small constant added to the denominator. Both are $n$-input $n$-output functions $\mathbf y = f(\mathbf x)$.

Following Softmax-IG (Eq.~\eqref{eq:softmax_ig}), the relevance of $x_i$ is written as
\[
  R(x_i) = \sum_{k=1}^{n} x_i \left[\int_0^1 \frac{\partial y_k}{\partial x_i}(\alpha\mathbf x)\,d\alpha\right] \frac{R(y_k)}{y_k},
\]
where $y_k = \mathrm{LayerNorm}(\mathbf x)_k$ or $y_k = \mathrm{RMSNorm}(\mathbf x)_k$. Evaluating this definite integral yields
\[
  R(x_i) = \sum_{k=1}^{n} x_i \big[(a_{ki} - b_i)\,g_\epsilon(s) + b_i\big] R(y_k),
\]
where $\delta_{ki}$ is the Kronecker delta,
\[
  \begin{alignedat}{3} &\text{LayerNorm:}\quad && a_{ki} = \frac{\delta_{ki} - 1/n}{x_k - \mu}, \quad && b_i = \frac{x_i - \mu}{n\sigma^2}, \quad s = \sigma, \\[2pt] &\text{RMSNorm:} && a_{ki} = \frac{\delta_{ki}}{x_k}, && b_i = \frac{x_i}{n r^2}, \quad s = r, \end{alignedat}
\]
and
\[
  g_\epsilon(s) = \frac{\sqrt{s^2 + \epsilon}}{s}\ln\frac{s + \sqrt{s^2 + \epsilon}}{\sqrt{\epsilon}}.
\]

To decide whether to apply an approach like Softmax-IG to the relevance distribution of LayerNorm and RMSNorm, we examine how much this relevance changes with $\epsilon$.

For example, when we take $\mathbf x = (1, 2, 4)$ for LayerNorm and $\mathbf x = (1, 2)$ for RMSNorm with $R(y_1) = 1$ (and $0$ for the other outputs), the equations above become, for LayerNorm,
\[
  \begin{aligned} \big(R(x_1), R(x_2), R(x_3)\big) &= \frac{1}{7}(-2, -1, 10) \\ &\quad + \frac{3}{14}(-1, 3, -2)\,g_\epsilon\big(\sqrt{14}/3\big), \end{aligned}
\]
and, for RMSNorm,
\[
  \begin{aligned} \big(R(x_1), R(x_2)\big) &= \frac{1}{5}(1, 4) \\ &\quad + \frac{4}{5}(1, -1)\,g_\epsilon\big(\sqrt{5/2}\big). \end{aligned}
\]

\begin{figure*}[tbp]
  \centering
  \includegraphics[width=\linewidth,height=0.45\textheight,keepaspectratio]{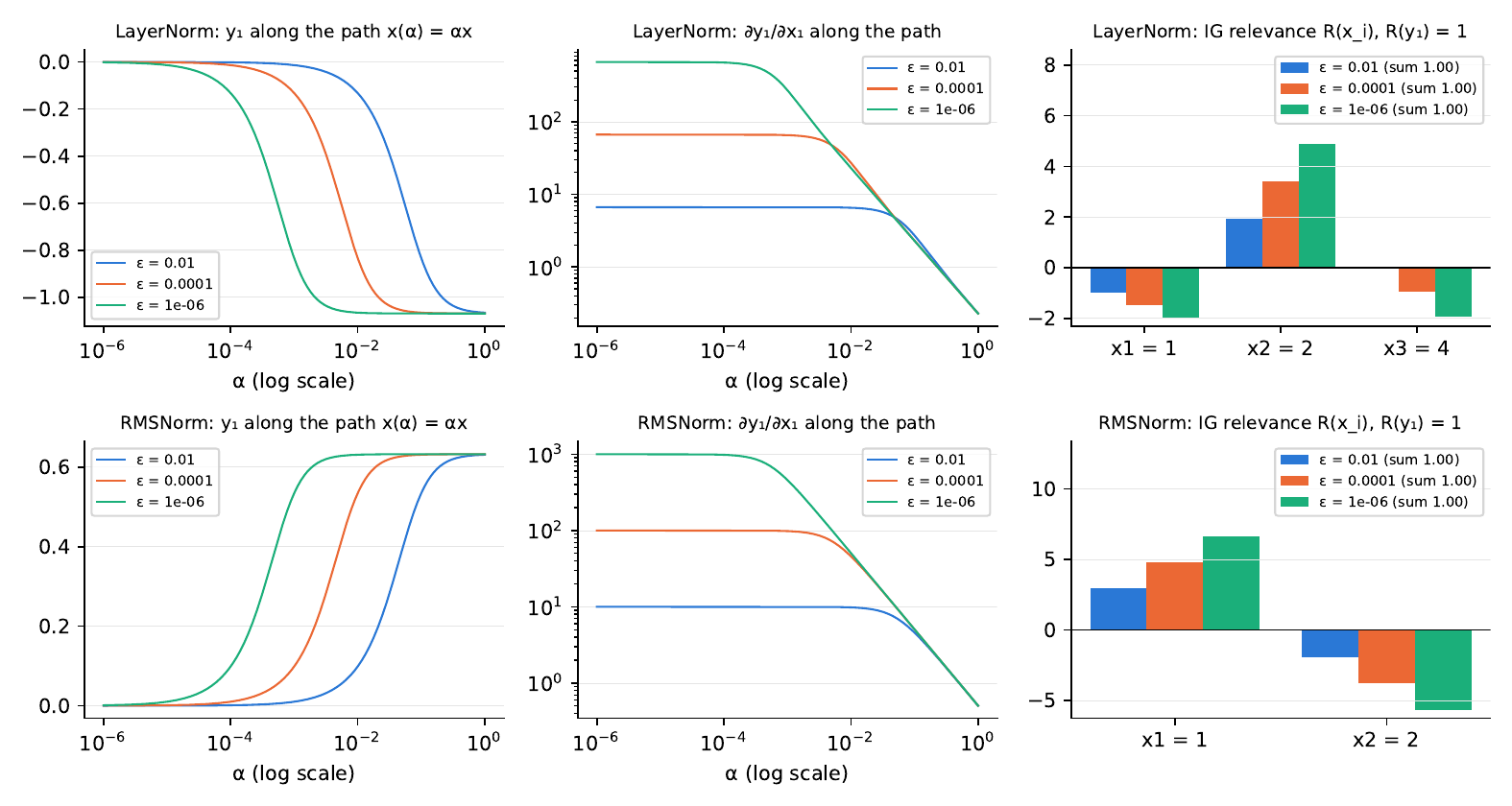}
  \caption{The approach of Softmax-IG on LayerNorm with $\mathbf x = (1, 2, 4)$ in the top row and RMSNorm with $\mathbf x = (1, 2)$ in the bottom row for $R(y_1) = 1$ and $\epsilon = 10^{-2}, 10^{-4}, 10^{-6}$. Left: $y_1$ along the path $\mathbf x(\alpha) = \alpha\mathbf x$. Middle: $\partial y_1/\partial x_1$ along the path. Right: input relevance $R(x_i)$.}
  \label{fig:app_norm_eps}
\end{figure*}

For $\epsilon = 10^{-2}, 10^{-4}, 10^{-6}$ ($\epsilon$ is $10^{-5}$ or $10^{-6}$ in all ViTs and LLMs in this paper), LayerNorm gives $\big(R(x_1), R(x_2), R(x_3)\big) = (-0.98, 1.93, 0.04)$, $(-1.47, 3.41, -0.94)$, and $(-1.96, 4.89, -1.92)$, and RMSNorm gives $\big(R(x_1), R(x_2)\big) = (2.97, -1.97)$, $(4.81, -3.81)$, and $(6.65, -5.65)$ (Fig.~\ref{fig:app_norm_eps}). While the sum stays $1$, from $\epsilon = 10^{-2}$ to $10^{-6}$ the sign of $R(x_3)$ of LayerNorm flips. As $\epsilon \to 0$, $\big(R(x_1), R(x_2), R(x_3)\big) \to (-\infty, \infty, -\infty)$ for LayerNorm and $\big(R(x_1), R(x_2)\big) \to (\infty, -\infty)$ for RMSNorm, because $g_\epsilon(s) \to \infty$. Since the sign of the relevance flips and its magnitude diverges as $\epsilon \to 0$, even though $\epsilon$ is merely a constant added to the denominator for numerical stability, we did not adopt the approach of Softmax-IG for LayerNorm and RMSNorm.

\section{Details of the ViT Experiments}
\label{sec:app_impl}

\subsection{Segmentation Test, Computation Time, and Relevance Loss over \texorpdfstring{$M$}{M} (Sec.~\ref{sec:exp_m})}
\label{sec:app_impl_m}

For DeiT, we used AttnLRP in the public GitHub implementation of PA-LRP~\cite{bakish2025palrp} at commit \texttt{1e0d0ce} and the pretrained DeiT-Tiny, DeiT-Small, and DeiT-Base weights loaded by that implementation~\cite{touvron2021deit}. We implemented Softmax-IG and Bias-to-V on top of this AttnLRP implementation.

For the segmentation test, we used all 4,276 images of ImageNet-Segmentation~\cite{guillaumin2014imagenet}. For computation time, we took every 909th image from the 50,000 ImageNet validation images, for a total of 55 images; we used the first 5 images for warm-up and the remaining 50 images for measuring computation time. For the relevance loss caused by linearization error, we took every 250th image from the 50,000 ImageNet validation images, for a total of 200 images.

For the segmentation test, we followed the evaluation code of the public PA-LRP implementation to compute pixAcc, mIoU, and mAP. For computation time, we measured the time from feeding an image into the model until the computation of the input relevance is completed via the forward pass and the relevance backward pass.

\begin{table*}[tbp]
  \centering
  \small
  \caption{Segmentation test of AttnLRP + Softmax-IG ($M = m$) for all evaluated $m$ on DeiT (\%; ImageNet-Segmentation, 4,276 images). $M = 1$ is AttnLRP. Bold: best within 1SE per column. \better/\worse: better/worse than AttnLRP by more than 1SE. The other experiments use $M = 128$. $\pm$: standard error across images (2,000 bootstrap resamples of the images).}
  \label{tab:41_seg}
  \resizebox{\ifdim\width>\textwidth\textwidth\else\width\fi}{!}{%
  \begin{tabular}{@{}lccccccccc@{}}
    \toprule
    & \multicolumn{3}{c}{DeiT-Tiny} & \multicolumn{3}{c}{DeiT-Small} & \multicolumn{3}{c}{DeiT-Base} \\
    \cmidrule(lr){2-4} \cmidrule(lr){5-7} \cmidrule(lr){8-10}
    $M$ & pixAcc $\uparrow$ & mIoU $\uparrow$ & mAP $\uparrow$ & pixAcc $\uparrow$ & mIoU $\uparrow$ & mAP $\uparrow$ & pixAcc $\uparrow$ & mIoU $\uparrow$ & mAP $\uparrow$ \\
    \midrule
    1 (AttnLRP)\nomark & 70.21 $\pm$ 0.18\nomark & 47.49 $\pm$ 0.13\nomark & 72.54 $\pm$ 0.26\nomark & \textbf{67.92 $\pm$ 0.16}\nomark & 45.51 $\pm$ 0.12\nomark & 72.12 $\pm$ 0.25\nomark & 71.66 $\pm$ 0.19\nomark & 48.87 $\pm$ 0.15\nomark & 75.21 $\pm$ 0.26\nomark \\
    2\nomark & 70.52 $\pm$ 0.17\better & 48.08 $\pm$ 0.13\better & 73.20 $\pm$ 0.26\better & 67.06 $\pm$ 0.15\worse & 45.02 $\pm$ 0.11\worse & 72.42 $\pm$ 0.25\better & \textbf{72.01 $\pm$ 0.19}\better & 49.47 $\pm$ 0.15\better & 75.88 $\pm$ 0.26\better \\
    4\nomark & 70.81 $\pm$ 0.18\better & 48.44 $\pm$ 0.14\better & 73.57 $\pm$ 0.26\better & 67.52 $\pm$ 0.16\worse & 45.51 $\pm$ 0.12\nomark & 73.00 $\pm$ 0.25\better & \textbf{72.06 $\pm$ 0.18}\better & \textbf{49.62 $\pm$ 0.15}\better & \textbf{76.07 $\pm$ 0.25}\better \\
    8\nomark & \textbf{70.95 $\pm$ 0.17}\better & 48.61 $\pm$ 0.14\better & \textbf{73.76 $\pm$ 0.26}\better & 67.71 $\pm$ 0.16\worse & 45.73 $\pm$ 0.12\better & 73.29 $\pm$ 0.26\better & \textbf{72.08 $\pm$ 0.19}\better & \textbf{49.68 $\pm$ 0.16}\better & \textbf{76.16 $\pm$ 0.26}\better \\
    16\nomark & \textbf{71.02 $\pm$ 0.18}\better & \textbf{48.70 $\pm$ 0.14}\better & \textbf{73.86 $\pm$ 0.27}\better & \textbf{67.82 $\pm$ 0.15}\nomark & \textbf{45.84 $\pm$ 0.12}\better & \textbf{73.44 $\pm$ 0.25}\better & \textbf{72.08 $\pm$ 0.19}\better & \textbf{49.71 $\pm$ 0.16}\better & \textbf{76.20 $\pm$ 0.27}\better \\
    32\nomark & \textbf{71.05 $\pm$ 0.18}\better & \textbf{48.74 $\pm$ 0.14}\better & \textbf{73.91 $\pm$ 0.26}\better & \textbf{67.87 $\pm$ 0.16}\nomark & \textbf{45.90 $\pm$ 0.12}\better & \textbf{73.51 $\pm$ 0.25}\better & \textbf{72.08 $\pm$ 0.19}\better & \textbf{49.72 $\pm$ 0.16}\better & \textbf{76.22 $\pm$ 0.26}\better \\
    64\nomark & \textbf{71.07 $\pm$ 0.18}\better & \textbf{48.76 $\pm$ 0.14}\better & \textbf{73.93 $\pm$ 0.25}\better & \textbf{67.90 $\pm$ 0.16}\nomark & \textbf{45.93 $\pm$ 0.12}\better & \textbf{73.55 $\pm$ 0.25}\better & \textbf{72.08 $\pm$ 0.18}\better & \textbf{49.72 $\pm$ 0.16}\better & \textbf{76.23 $\pm$ 0.25}\better \\
    \textbf{128}\nomark & \textbf{71.08 $\pm$ 0.17}\better & \textbf{48.77 $\pm$ 0.14}\better & \textbf{73.94 $\pm$ 0.26}\better & \textbf{67.92 $\pm$ 0.16}\nomark & \textbf{45.95 $\pm$ 0.12}\better & \textbf{73.57 $\pm$ 0.25}\better & \textbf{72.08 $\pm$ 0.19}\better & \textbf{49.73 $\pm$ 0.16}\better & \textbf{76.24 $\pm$ 0.26}\better \\
    256\nomark & \textbf{71.08 $\pm$ 0.18}\better & \textbf{48.78 $\pm$ 0.14}\better & \textbf{73.95 $\pm$ 0.26}\better & \textbf{67.92 $\pm$ 0.16}\nomark & \textbf{45.96 $\pm$ 0.12}\better & \textbf{73.58 $\pm$ 0.26}\better & \textbf{72.08 $\pm$ 0.19}\better & \textbf{49.73 $\pm$ 0.15}\better & \textbf{76.24 $\pm$ 0.27}\better \\
    512\nomark & \textbf{71.08 $\pm$ 0.18}\better & \textbf{48.78 $\pm$ 0.15}\better & \textbf{73.95 $\pm$ 0.27}\better & \textbf{67.93 $\pm$ 0.16}\nomark & \textbf{45.96 $\pm$ 0.12}\better & \textbf{73.58 $\pm$ 0.26}\better & \textbf{72.08 $\pm$ 0.19}\better & \textbf{49.73 $\pm$ 0.16}\better & \textbf{76.24 $\pm$ 0.26}\better \\
    \bottomrule
  \end{tabular}%
  }
\end{table*}

\subsection{Relevance Loss in Attention, Segmentation Test, and Perturbation Test with Bias-to-V (Sec.~\ref{sec:exp_btv})}
\label{sec:app_impl_btv}

For the relevance loss in attention, we used the same 200 images as for the relevance loss caused by linearization error in Sec.~\ref{sec:app_impl_m}. For the segmentation test, we used the same 4,276 images as for the segmentation test in Sec.~\ref{sec:app_impl_m}. For the perturbation test, we used the same 5,000 images as the public PA-LRP implementation at commit \texttt{1e0d0ce}, which randomly selects them from the ImageNet validation set with seed 42. We followed the evaluation code of the same implementation and computed relevance for the ground-truth class.

\subsection{Explanation Performance on ViTs (Sec.~\ref{sec:exp_vit})}
\label{sec:app_impl_vit}

For the seven ViTs, which are SigLIP~\cite{zhai2023siglip}, EVA2-S~\cite{fang2024eva02}, DeiT3-H~\cite{touvron2022deit3}, ViT-L~\cite{dosovitskiy2021vit,steiner2022augreg}, CLIP-H~\cite{radford2021clip,cherti2023openclip}, FlexiViT-L~\cite{beyer2023flexivit}, and BEiT2-L~\cite{peng2022beitv2}, we used AttnLRP in the public GitHub implementation of LibraGrad~\cite{mehri2025libragrad} at commit \texttt{79e2ae9} and the pretrained weights loaded by that implementation. We implemented Softmax-IG and Bias-to-V on top of this AttnLRP implementation.

We used the same 5,000 images as the public LibraGrad implementation, which selects them from the ImageNet-S~\cite{gao2022imagenets} validation set, and followed its image exclusion criterion, which excludes images whose object mask occupies less than 5\% of the image after preprocessing to match the input format expected by each model. For segmentation AP, we followed the evaluation code of the same implementation.

\section{Experiments on LLMs}
\label{sec:app_llm}

\begin{table*}[p]
  \centering
  \small
  \caption{Perturbation test on LLMs (1,000 correctly answered questions from ARC-Easy). Bold: best within 1SE per row. \better/\worse: better/worse than AttnLRP by more than 1SE.}
  \label{tab:44_llm}
  \resizebox{\ifdim\width>\textwidth\textwidth\else\width\fi}{!}{%
  \begin{tabular}{@{}lcccccccc@{}}
    \toprule
    & \multicolumn{4}{c}{AU-AC $\uparrow$} & \multicolumn{4}{c}{AU-MSE $\downarrow$} \\
    \cmidrule(lr){2-5} \cmidrule(l){6-9}
    Model & AttnLRP & \makecell{+ Softmax-IG} & \makecell{+ Bias-to-V} & \makecell{+ Softmax-IG\\+ Bias-to-V} & AttnLRP & \makecell{+ Softmax-IG} & \makecell{+ Bias-to-V} & \makecell{+ Softmax-IG\\+ Bias-to-V} \\
    \midrule
    Qwen2.5-1.5B & 0.288 $\pm$ .003\nomark & \textbf{0.326 $\pm$ .003}\better & 0.253 $\pm$ .002\worse & 0.274 $\pm$ .002\worse & 100.0 $\pm$ 0.8\nomark & \textbf{96.2 $\pm$ 0.8}\better & 114.9 $\pm$ 1.0\worse & 105.5 $\pm$ 1.0\worse \\
    Qwen2.5-3B & 0.379 $\pm$ .005\nomark & \textbf{0.491 $\pm$ .004}\better & 0.333 $\pm$ .004\worse & 0.425 $\pm$ .004\better & 203.8 $\pm$ 2.0\nomark & \textbf{188.0 $\pm$ 1.8}\better & 206.8 $\pm$ 1.9\worse & 192.2 $\pm$ 1.8\better \\
    Qwen2.5-7B & 0.524 $\pm$ .004\nomark & \textbf{0.531 $\pm$ .004}\better & 0.435 $\pm$ .004\worse & 0.474 $\pm$ .004\worse & 167.3 $\pm$ 1.2\nomark & \textbf{164.6 $\pm$ 1.1}\better & 182.0 $\pm$ 1.5\worse & 174.4 $\pm$ 1.3\worse \\
    \midrule
    Qwen3-1.7B & \textbf{0.602 $\pm$ .004}\nomark & 0.506 $\pm$ .003\worse & \textbf{0.599 $\pm$ .004}\nomark & 0.590 $\pm$ .005\worse & 49.9 $\pm$ 0.3\nomark & 54.8 $\pm$ 0.4\worse & 49.7 $\pm$ 0.4\nomark & \textbf{48.7 $\pm$ 0.4}\better \\
    Qwen3-4B & 0.433 $\pm$ .003\nomark & \textbf{0.522 $\pm$ .004}\better & 0.500 $\pm$ .004\better & 0.506 $\pm$ .004\better & 53.6 $\pm$ 0.4\nomark & \textbf{50.8 $\pm$ 0.4}\better & 63.5 $\pm$ 0.6\worse & 64.5 $\pm$ 0.6\worse \\
    Qwen3-8B & \textbf{0.513 $\pm$ .003}\nomark & \textbf{0.515 $\pm$ .003}\nomark & 0.455 $\pm$ .003\worse & 0.458 $\pm$ .004\worse & \textbf{43.9 $\pm$ 0.3}\nomark & 47.3 $\pm$ 0.3\worse & 70.0 $\pm$ 0.6\worse & 74.7 $\pm$ 0.6\worse \\
    \midrule
    Gemma3-1B & 0.140 $\pm$ .005\nomark & 0.362 $\pm$ .007\better & 0.352 $\pm$ .007\better & \textbf{0.380 $\pm$ .006}\better & 217.2 $\pm$ 1.8\nomark & 165.0 $\pm$ 1.9\better & 169.1 $\pm$ 2.1\better & \textbf{144.9 $\pm$ 0.9}\better \\
    Gemma3-4B & \textbf{0.125 $\pm$ .002}\nomark & 0.118 $\pm$ .002\worse & 0.120 $\pm$ .002\worse & \textbf{0.125 $\pm$ .002}\nomark & \textbf{169.3 $\pm$ 1.1}\nomark & 176.6 $\pm$ 1.2\worse & 179.8 $\pm$ 1.2\worse & 183.2 $\pm$ 1.3\worse \\
    Gemma3-12B & 0.040 $\pm$ .000\nomark & \textbf{0.083 $\pm$ .003}\better & 0.048 $\pm$ .001\better & 0.046 $\pm$ .001\better & 282.2 $\pm$ 1.4\nomark & 261.3 $\pm$ 2.8\better & \textbf{255.5 $\pm$ 1.3}\better & 308.0 $\pm$ 1.7\worse \\
    \bottomrule
  \end{tabular}%
  }
\end{table*}

In addition to the ViTs in Sec.~\ref{sec:experiments}, we compared the four methods, which are AttnLRP, AttnLRP + Softmax-IG ($M = 128$), AttnLRP + Bias-to-V, and AttnLRP + Softmax-IG ($M = 128$) + Bias-to-V, on nine LLMs: Qwen2.5-1.5B, -3B, and -7B~\cite{qwen25}, Qwen3-1.7B, -4B, and -8B~\cite{qwen3}, and Gemma3-1B, -4B, and -12B~\cite{gemma3}. We used AttnLRP in the public GitHub implementation of LXT~\cite{achtibat2024attnlrp} at commit \texttt{3cd6d0d} and the pretrained weights of each model, and implemented Softmax-IG and Bias-to-V on top of this AttnLRP implementation.

For each model and evaluation, we followed the public GitHub implementation of PA-LRP~\cite{bakish2025palrp} at commit \texttt{1e0d0ce}: we used 1,000 questions from ARC-Easy~\cite{clark2018arc} that the model answers correctly, and ran the perturbation test with two metrics, AU-AC ($\uparrow$) and AU-MSE ($\downarrow$)~\cite{ali2022xai,zimerman2025explaining}. As in Sec.~\ref{sec:experiments}, each value is better (\better) or worse (\worse) than that of AttnLRP only when the difference exceeds one standard error (1SE) of the better value, where $\pm$ in the table denotes the standard error across questions. A model is improved when at least one of the two metrics is \better\ and neither is \worse, degraded when at least one is \worse\ and neither is \better, and neither improved nor degraded otherwise.

On the nine LLMs (Table~\ref{tab:44_llm}), AttnLRP + Softmax-IG ($M = 128$) improves explanation performance on 6 models and degrades it on 3 models. AttnLRP + Bias-to-V degrades it on 5, improves it on 2, and neither improves nor degrades it on 2. AttnLRP + Softmax-IG ($M = 128$) + Bias-to-V improves it on only 2, degrades it on 4, and neither improves nor degrades it on 3.

\section{Additional Qualitative Results on ViTs}
\label{sec:app_vit_maps}

\subsection{Relevance Maps over \texorpdfstring{$M$}{M} (Sec.~\ref{sec:exp_m})}
\label{sec:app_maps_m}

\begin{figure*}[tbp]
  \centering
  \includegraphics[width=\linewidth,height=0.45\textheight,keepaspectratio]{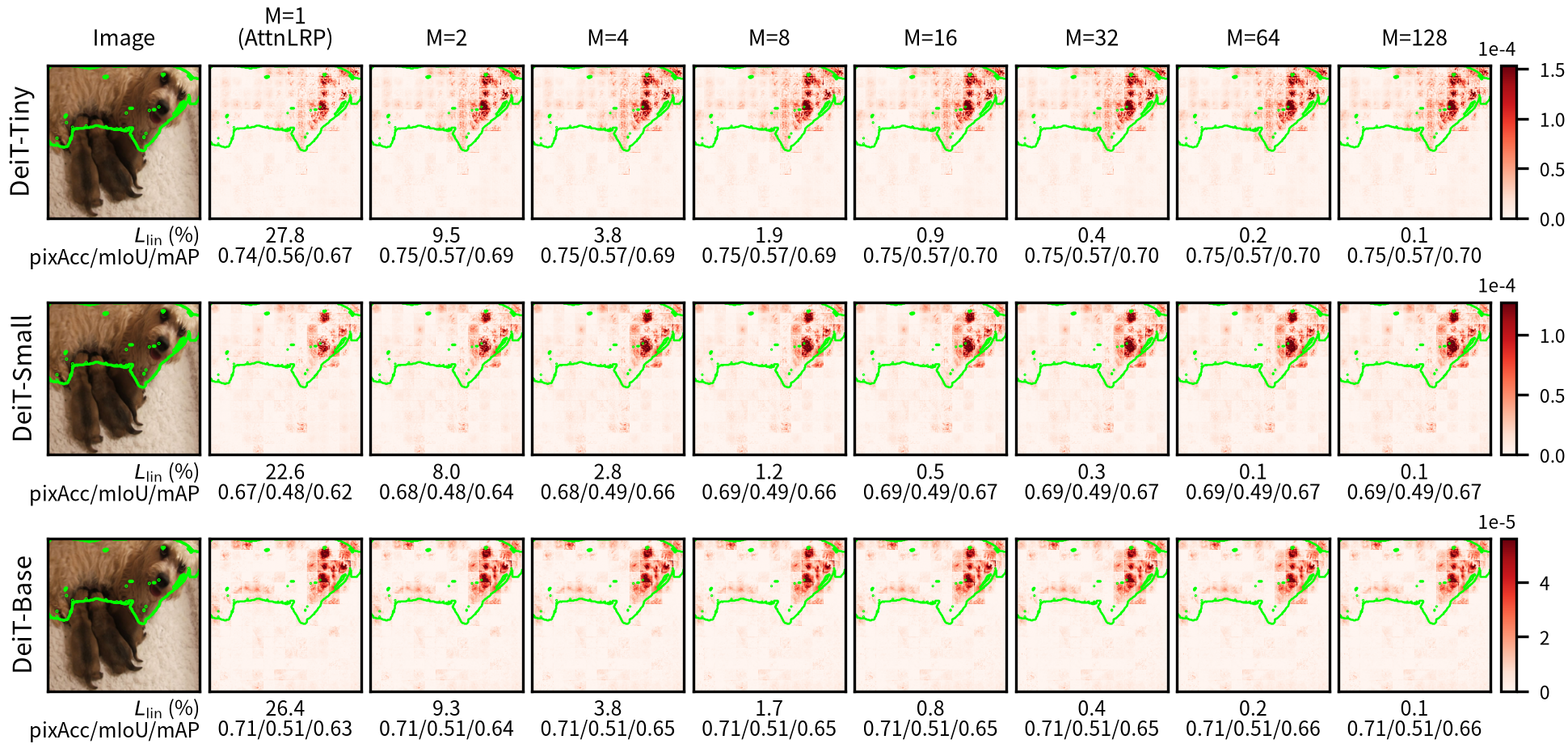}
  \caption{Relevance maps of AttnLRP + Softmax-IG ($M = m$) for $m = 1, 2, 4, \dots, 128$ on DeiT-Tiny, DeiT-Small, and DeiT-Base (top to bottom), for the same image. The green contour shows the object region. Each row uses a common linear color scale; the numbers under each map are explained under the leftmost image: the relevance loss caused by linearization error $L_{\mathrm{lin}}$ of that image (\%, Eq.~\eqref{eq:loss_lin}; first line), and the pixAcc, mIoU, and mAP of that image in the segmentation test (second line).}
  \label{fig:app_maps_M}
\end{figure*}

Fig.~\ref{fig:app_maps_M} shows how the relevance map of AttnLRP + Softmax-IG ($M = m$) changes as $M$ increases for $m = 1, 2, 4, \dots, 128$ on DeiT-Tiny, DeiT-Small, and DeiT-Base, using the first image in the evaluation order of ImageNet-Segmentation.

\subsection{Relevance Maps with Bias-to-V on DeiT (Sec.~\ref{sec:exp_btv})}
\label{sec:app_maps_deit}

\begin{figure*}[p]
  \centering
  \includegraphics[width=\linewidth,height=0.85\textheight,keepaspectratio]{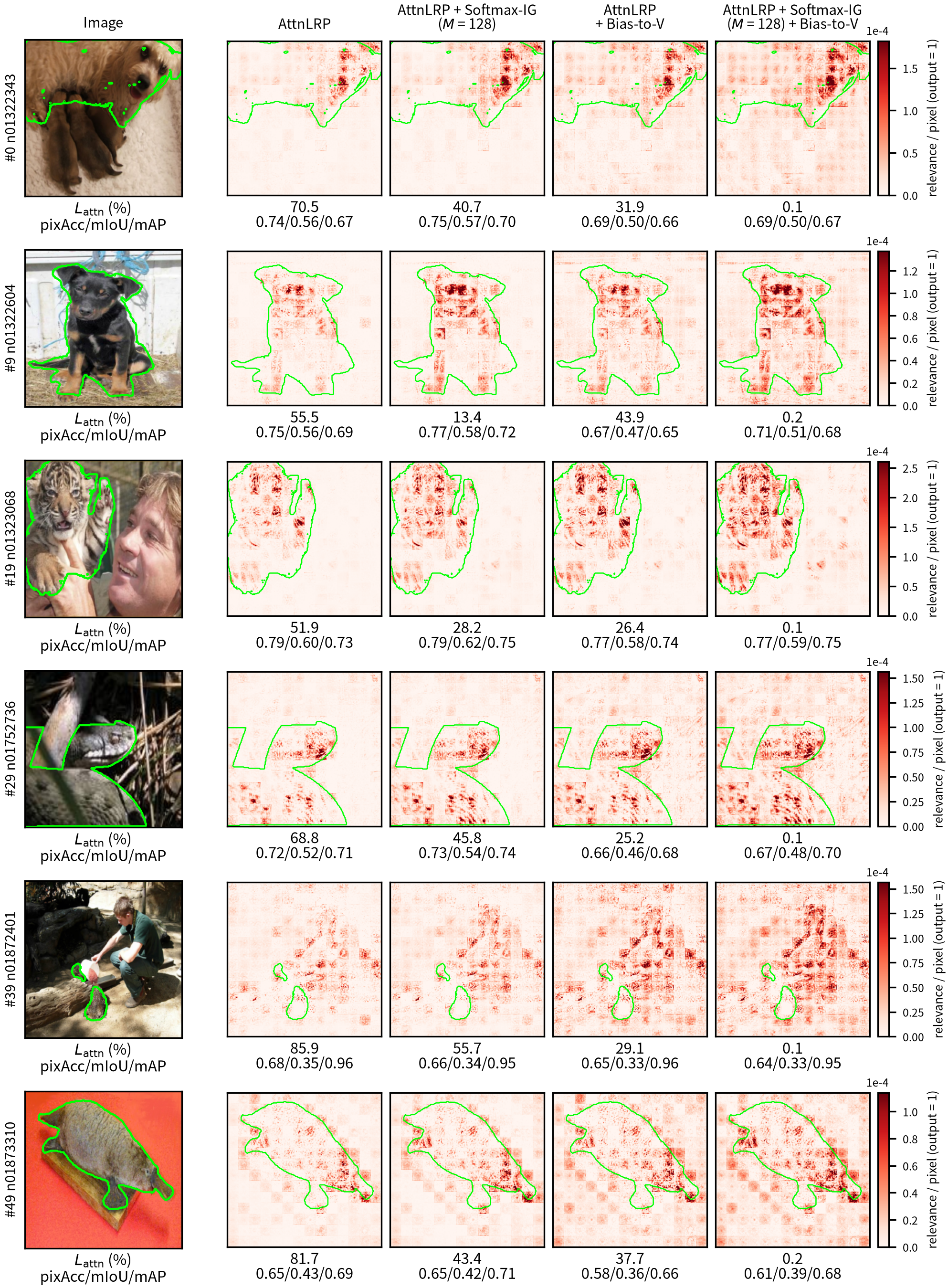}
  \caption{Relevance maps of the four methods, which are AttnLRP, AttnLRP + Softmax-IG ($M = 128$), AttnLRP + Bias-to-V, and AttnLRP + Softmax-IG ($M = 128$) + Bias-to-V, on DeiT-Tiny. The green contour shows the object region, and the colorbar at the right end of each row shows the relevance value per pixel when the output relevance, i.e., the relevance of the logit of the predicted class from which the propagation starts, is set to 1. The numbers under each map are explained under the leftmost image: the relevance loss in attention $L_{\mathrm{attn}}$ of that image (\%, Eq.~\eqref{eq:loss_attn}; first line), and the pixAcc, mIoU, and mAP of that image in the segmentation test (second line).}
  \label{fig:app_heatmaps}
\end{figure*}

\begin{figure*}[p]
  \centering
  \includegraphics[width=\linewidth,height=0.85\textheight,keepaspectratio]{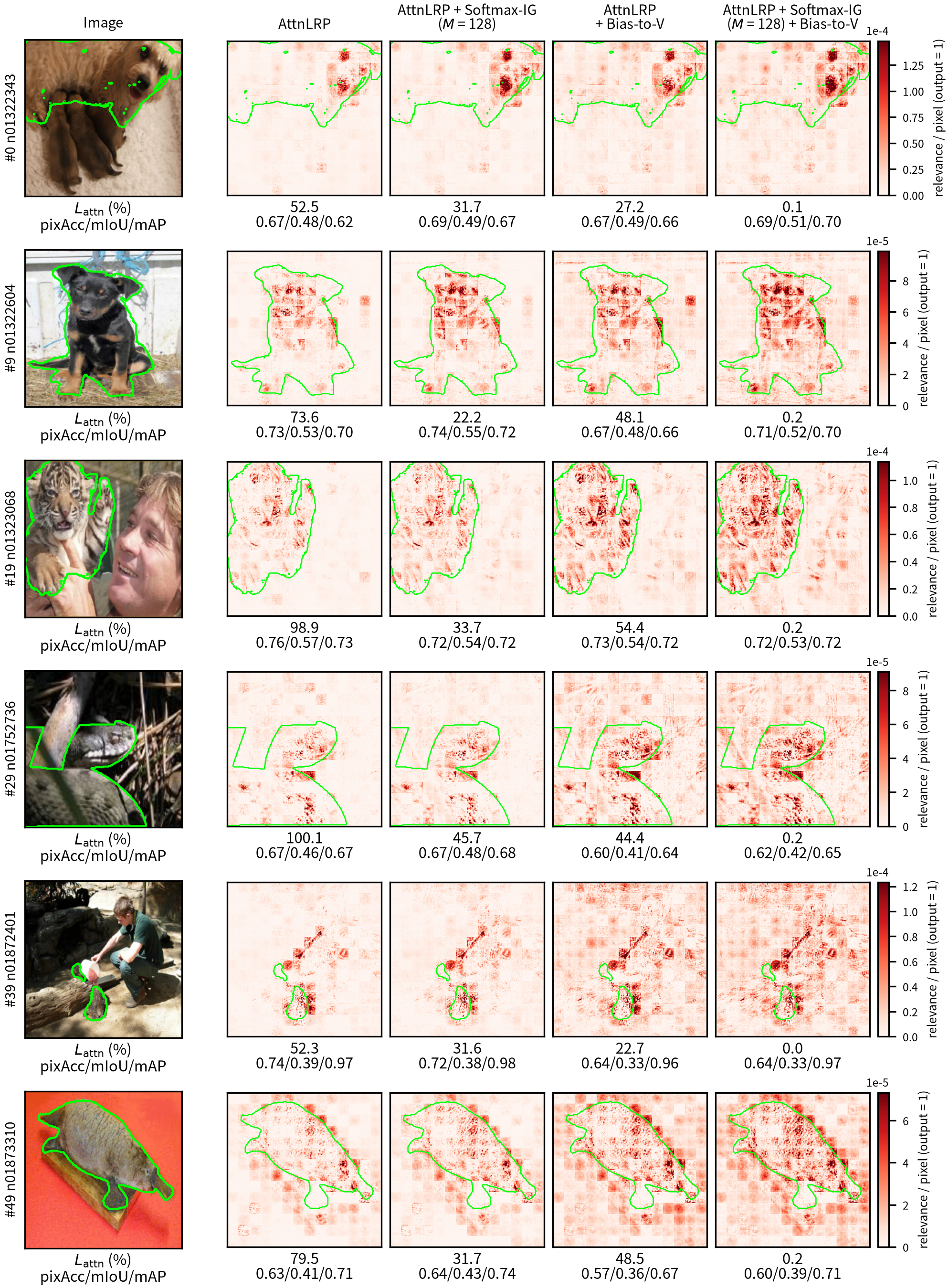}
  \caption{Relevance maps of the four methods, which are AttnLRP, AttnLRP + Softmax-IG ($M = 128$), AttnLRP + Bias-to-V, and AttnLRP + Softmax-IG ($M = 128$) + Bias-to-V, on DeiT-Small. The green contour shows the object region, and the colorbar at the right end of each row shows the relevance value per pixel when the output relevance, i.e., the relevance of the logit of the predicted class from which the propagation starts, is set to 1. The numbers under each map are explained under the leftmost image: the relevance loss in attention $L_{\mathrm{attn}}$ of that image (\%, Eq.~\eqref{eq:loss_attn}; first line), and the pixAcc, mIoU, and mAP of that image in the segmentation test (second line).}
  \label{fig:app_heatmaps_small}
\end{figure*}

\begin{figure*}[p]
  \centering
  \includegraphics[width=\linewidth,height=0.85\textheight,keepaspectratio]{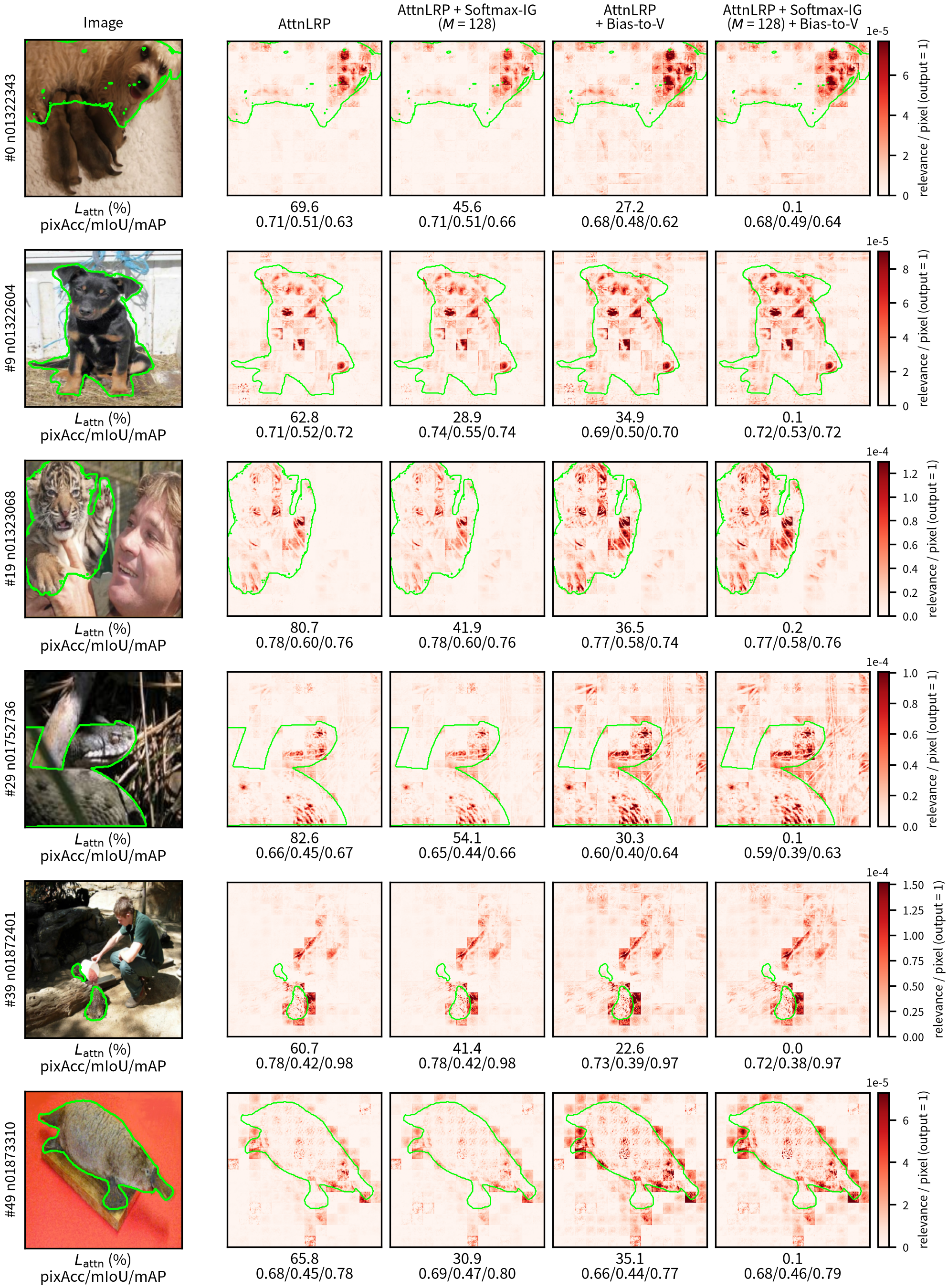}
  \caption{Relevance maps of the four methods, which are AttnLRP, AttnLRP + Softmax-IG ($M = 128$), AttnLRP + Bias-to-V, and AttnLRP + Softmax-IG ($M = 128$) + Bias-to-V, on DeiT-Base. The green contour shows the object region, and the colorbar at the right end of each row shows the relevance value per pixel when the output relevance, i.e., the relevance of the logit of the predicted class from which the propagation starts, is set to 1. The numbers under each map are explained under the leftmost image: the relevance loss in attention $L_{\mathrm{attn}}$ of that image (\%, Eq.~\eqref{eq:loss_attn}; first line), and the pixAcc, mIoU, and mAP of that image in the segmentation test (second line).}
  \label{fig:app_heatmaps_base}
\end{figure*}

Figs.~\ref{fig:app_heatmaps}--\ref{fig:app_heatmaps_base} show the relevance maps of the four methods, which are AttnLRP, AttnLRP + Softmax-IG ($M = 128$), AttnLRP + Bias-to-V, and AttnLRP + Softmax-IG ($M = 128$) + Bias-to-V, on DeiT-Tiny, DeiT-Small, and DeiT-Base, using the first image of each of the first six classes in the evaluation order of ImageNet-Segmentation.

\subsection{Relevance Maps on Seven ViTs (Sec.~\ref{sec:exp_vit})}
\label{sec:app_maps_vit7}

\begin{figure*}[p]
  \centering
  \includegraphics[width=\linewidth,height=0.86\textheight,keepaspectratio]{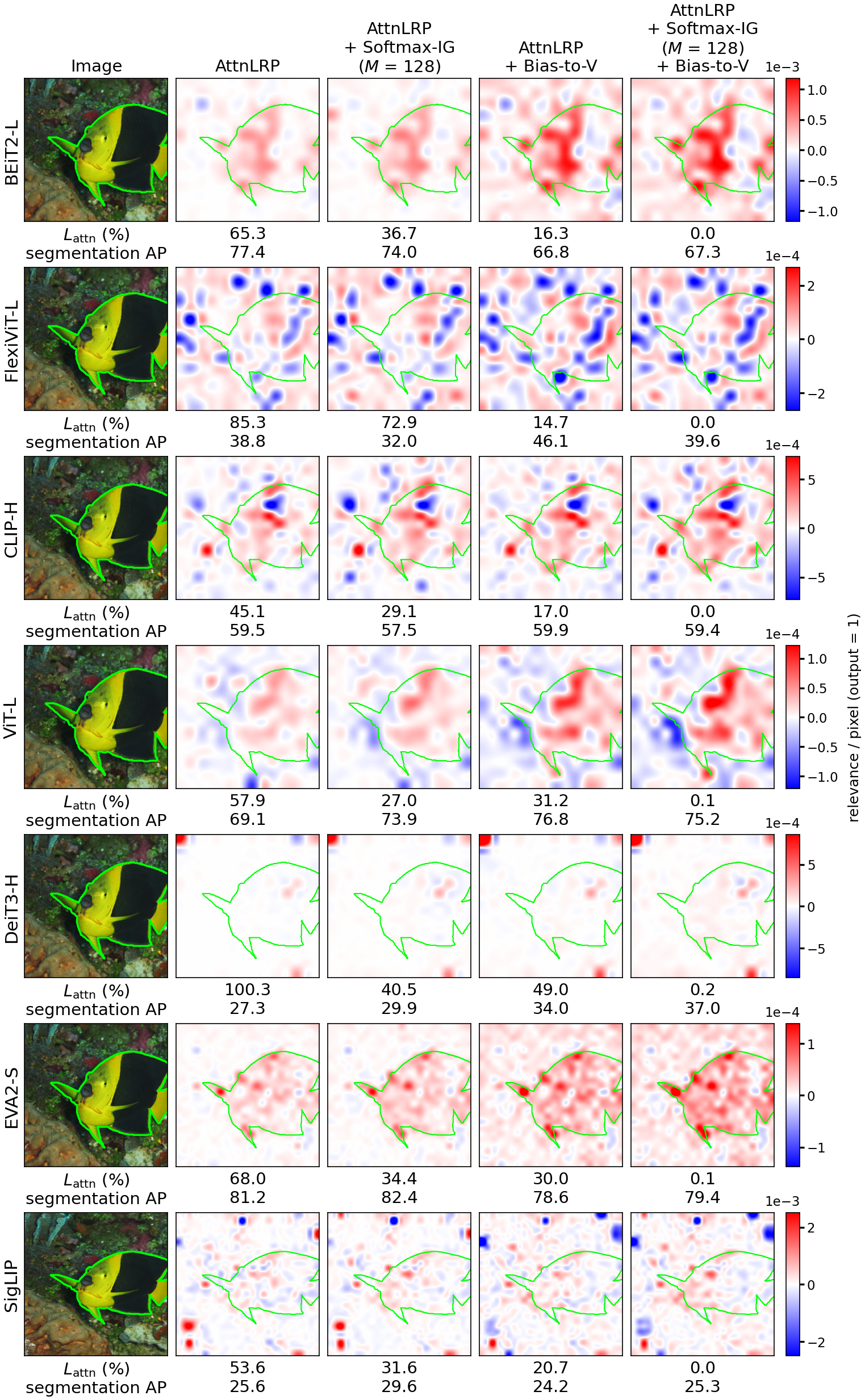}
  \caption{Relevance maps of the four methods, which are AttnLRP, AttnLRP + Softmax-IG ($M = 128$), AttnLRP + Bias-to-V, and AttnLRP + Softmax-IG ($M = 128$) + Bias-to-V, on BEiT2-L, FlexiViT-L, CLIP-H, ViT-L, DeiT3-H, EVA2-S, and SigLIP (top to bottom), for the same image (the first in evaluation order) preprocessed for each model. The green contour shows the object region. Each row uses a common linear color scale, and the colorbar at its right end shows the relevance value per pixel when the output relevance, i.e., the logit of the ground-truth class from which the propagation starts, is set to 1 (red is positive and blue is negative). The numbers under each map are explained under the leftmost image: the relevance loss in attention $L_{\mathrm{attn}}$ of that image (\%, Eq.~\eqref{eq:loss_attn}; first line), and the segmentation AP (\%) of that image (second line).}
  \label{fig:app_maps7}
\end{figure*}

Fig.~\ref{fig:app_maps7} shows the relevance maps of the four methods, which are AttnLRP, AttnLRP + Softmax-IG ($M = 128$), AttnLRP + Bias-to-V, and AttnLRP + Softmax-IG ($M = 128$) + Bias-to-V, on the seven ViTs, using the first image in the evaluation order of ImageNet-S among those that remain after applying the exclusion criterion in Sec.~\ref{sec:app_impl_vit} for all seven models.

\section{Additional Qualitative Results on LLMs}
\label{sec:app_llm_more}

\begin{figure*}[tbp]
  \centering
  \includegraphics[width=\linewidth,height=0.85\textheight,keepaspectratio]{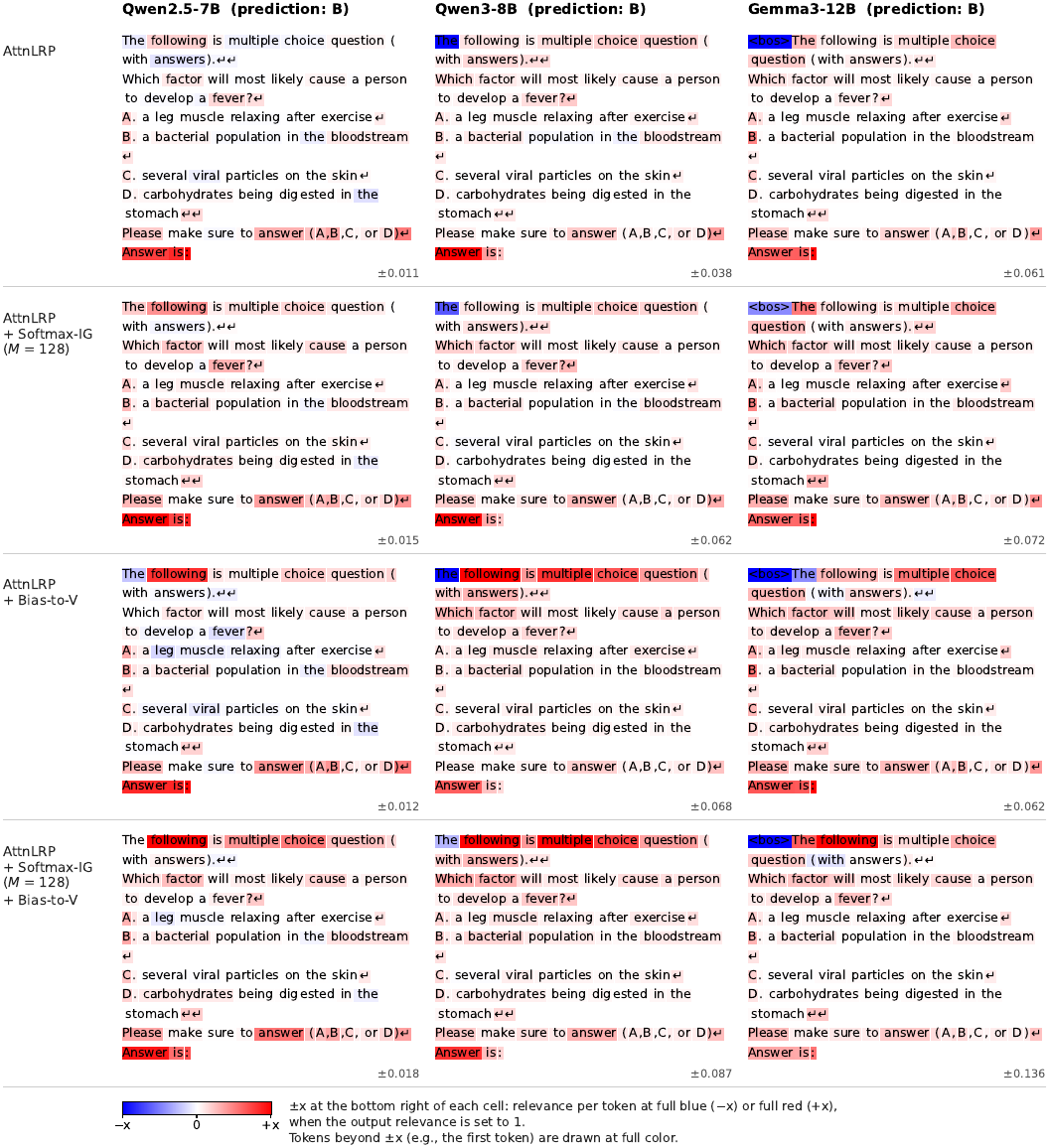}
  \caption{Relevance of each token for the four methods, which are AttnLRP, AttnLRP + Softmax-IG ($M = 128$), AttnLRP + Bias-to-V, and AttnLRP + Softmax-IG ($M = 128$) + Bias-to-V (rows), on Qwen2.5-7B, Qwen3-8B, and Gemma3-12B (columns). Red is positive and blue is negative, and $\hookleftarrow$ indicates a newline. The color of each cell is scaled by the maximum $|$relevance$|$ over the tokens other than the first one (\texttt{<bos>} for Gemma3-12B), because the first token often receives a relevance that is far larger than the others; its color is clipped. The number at the bottom right of each cell is the relevance per token at full color when the output relevance, i.e., the logit of the predicted answer token from which the propagation starts, is set to 1.}
  \label{fig:app_word_rel}
\end{figure*}

Fig.~\ref{fig:app_word_rel} shows the relevance of each token for one question from ARC-Easy across the four methods, which are AttnLRP, AttnLRP + Softmax-IG ($M = 128$), AttnLRP + Bias-to-V, and AttnLRP + Softmax-IG ($M = 128$) + Bias-to-V, on Qwen2.5-7B, Qwen3-8B, and Gemma3-12B, using the first question answered correctly by all three models in the evaluation order of Appendix~\ref{sec:app_llm}.

\section{Comparison with CP-LRP}
\label{sec:app_cplrp}

CP-LRP~\cite{ali2022xai,achtibat2024attnlrp} treats the attention weights as constants and passes all relevance of the attention output to the value. Like AttnLRP + Softmax-IG ($M = 128$) + Bias-to-V, it conserves the total relevance in Transformers, but it does not distribute relevance to the query and key. Tables~\ref{tab:app_cp_deit}--\ref{tab:app_cp_llm} compare the two methods with the rule of Sec.~\ref{sec:experiments}. CP-LRP is better on all three DeiT models and on 6 of the seven other ViTs, i.e., on 9 of 10 ViTs. On the LLMs, AttnLRP + Softmax-IG ($M = 128$) + Bias-to-V is better on 4 of 9 and CP-LRP on 2; the remaining 3 are neither.

\begin{table}[!htp]
  \centering
  \small
  \caption{AttnLRP + Softmax-IG ($M = 128$) + Bias-to-V and CP-LRP on DeiT: segmentation test (ImageNet-Segmentation, 4,276 images) and perturbation test (ImageNet, 5,000 images). Bold: better of the two by more than 1SE. $\pm$: standard error across images (for the segmentation test, 2,000 bootstrap resamples of the images).}
  \label{tab:app_cp_deit}
  \resizebox{\ifdim\width>\columnwidth\columnwidth\else\width\fi}{!}{%
  \begin{tabular}{@{}llcc@{}}
    \toprule
    Model & Metric & \makecell{AttnLRP + Softmax-IG\\($M{=}128$) + Bias-to-V} & CP-LRP \\
    \midrule
    Tiny & pixAcc $\uparrow$ & 66.78 $\pm$ 0.15 & \textbf{73.28 $\pm$ 0.17} \\
     & mIoU $\uparrow$ & 45.11 $\pm$ 0.11 & \textbf{51.46 $\pm$ 0.14} \\
     & mAP $\uparrow$ & 73.24 $\pm$ 0.26 & \textbf{75.58 $\pm$ 0.25} \\
     & Positive $\downarrow$ & 0.0569 $\pm$ 0.0020 & \textbf{0.0505 $\pm$ 0.0017} \\
     & Negative $\uparrow$ & 0.3392 $\pm$ 0.0041 & \textbf{0.3847 $\pm$ 0.0042} \\
    \midrule
    Small & pixAcc $\uparrow$ & 64.40 $\pm$ 0.12 & \textbf{72.55 $\pm$ 0.17} \\
     & mIoU $\uparrow$ & 43.21 $\pm$ 0.10 & \textbf{50.68 $\pm$ 0.14} \\
     & mAP $\uparrow$ & 73.24 $\pm$ 0.24 & \textbf{76.02 $\pm$ 0.25} \\
     & Positive $\downarrow$ & 0.1303 $\pm$ 0.0028 & \textbf{0.1073 $\pm$ 0.0023} \\
     & Negative $\uparrow$ & 0.4184 $\pm$ 0.0042 & \textbf{0.4750 $\pm$ 0.0041} \\
    \midrule
    Base & pixAcc $\uparrow$ & 69.93 $\pm$ 0.18 & \textbf{72.89 $\pm$ 0.18} \\
     & mIoU $\uparrow$ & 47.76 $\pm$ 0.14 & \textbf{50.73 $\pm$ 0.15} \\
     & mAP $\uparrow$ & 75.41 $\pm$ 0.26 & 75.65 $\pm$ 0.25 \\
     & Positive $\downarrow$ & 0.1336 $\pm$ 0.0025 & \textbf{0.1291 $\pm$ 0.0025} \\
     & Negative $\uparrow$ & \textbf{0.5296 $\pm$ 0.0039} & 0.5242 $\pm$ 0.0039 \\
    \bottomrule
  \end{tabular}%
  }
\end{table}

\begin{table}[!htp]
  \centering
  \small
  \caption{AttnLRP + Softmax-IG ($M = 128$) + Bias-to-V and CP-LRP: segmentation AP of the seven ViTs (\%, ImageNet-S). Bold: better of the two by more than 1SE.}
  \label{tab:app_cp_vit7}
  \resizebox{\ifdim\width>\columnwidth\columnwidth\else\width\fi}{!}{%
  \begin{tabular}{@{}lcc@{}}
    \toprule
    Model & \makecell{AttnLRP + Softmax-IG\\($M{=}128$) + Bias-to-V} & CP-LRP \\
    \midrule
    SigLIP & 37.44 $\pm$ 0.31 & \textbf{40.52 $\pm$ 0.30} \\
    EVA2-S & 71.81 $\pm$ 0.26 & \textbf{73.86 $\pm$ 0.25} \\
    DeiT3-H & 42.64 $\pm$ 0.31 & \textbf{49.43 $\pm$ 0.29} \\
    ViT-L & 49.31 $\pm$ 0.32 & \textbf{54.18 $\pm$ 0.31} \\
    CLIP-H & 52.00 $\pm$ 0.28 & \textbf{54.95 $\pm$ 0.28} \\
    FlexiViT-L & 45.44 $\pm$ 0.34 & \textbf{59.18 $\pm$ 0.30} \\
    BEiT2-L & \textbf{59.31 $\pm$ 0.32} & 55.57 $\pm$ 0.30 \\
    \bottomrule
  \end{tabular}%
  }
\end{table}

\begin{table}[!htp]
  \centering
  \small
  \caption{AttnLRP + Softmax-IG ($M = 128$) + Bias-to-V and CP-LRP on the nine LLMs: perturbation test (ARC-Easy, 1,000 correctly answered questions). Bold: better of the two by more than 1SE.}
  \label{tab:app_cp_llm}
  \resizebox{\ifdim\width>\columnwidth\columnwidth\else\width\fi}{!}{%
  \begin{tabular}{@{}lcccc@{}}
    \toprule
    & \multicolumn{2}{c}{AU-AC $\uparrow$} & \multicolumn{2}{c}{AU-MSE $\downarrow$} \\
    \cmidrule(lr){2-3} \cmidrule(lr){4-5}
    Model & \makecell{AttnLRP\\+ Softmax-IG\\($M{=}128$)\\+ Bias-to-V} & CP-LRP & \makecell{AttnLRP\\+ Softmax-IG\\($M{=}128$)\\+ Bias-to-V} & CP-LRP \\
    \midrule
    Qwen2.5-1.5B & \textbf{0.274 $\pm$ 0.002} & 0.211 $\pm$ 0.002 & \textbf{105.5 $\pm$ 1.0} & 111.4 $\pm$ 0.9 \\
    Qwen2.5-3B & \textbf{0.425 $\pm$ 0.004} & 0.404 $\pm$ 0.005 & \textbf{192.2 $\pm$ 1.8} & 206.3 $\pm$ 1.9 \\
    Qwen2.5-7B & \textbf{0.474 $\pm$ 0.004} & 0.379 $\pm$ 0.005 & \textbf{174.4 $\pm$ 1.3} & 186.4 $\pm$ 1.4 \\
    Qwen3-1.7B & \textbf{0.590 $\pm$ 0.005} & 0.459 $\pm$ 0.005 & 48.7 $\pm$ 0.4 & \textbf{45.2 $\pm$ 0.3} \\
    Qwen3-4B & \textbf{0.506 $\pm$ 0.004} & 0.457 $\pm$ 0.005 & 64.5 $\pm$ 0.6 & \textbf{53.8 $\pm$ 0.4} \\
    Qwen3-8B & \textbf{0.458 $\pm$ 0.004} & 0.405 $\pm$ 0.004 & 74.7 $\pm$ 0.6 & \textbf{70.9 $\pm$ 0.6} \\
    Gemma3-1B & \textbf{0.380 $\pm$ 0.006} & 0.342 $\pm$ 0.007 & \textbf{144.9 $\pm$ 0.9} & 152.2 $\pm$ 1.0 \\
    Gemma3-4B & 0.125 $\pm$ 0.002 & \textbf{0.299 $\pm$ 0.003} & 183.2 $\pm$ 1.3 & \textbf{120.9 $\pm$ 0.9} \\
    Gemma3-12B & 0.046 $\pm$ 0.001 & \textbf{0.235 $\pm$ 0.003} & 308.0 $\pm$ 1.7 & \textbf{104.1 $\pm$ 0.6} \\
    \bottomrule
  \end{tabular}%
  }
\end{table}

\section{Background Relevance with Bias-to-V}
\label{sec:app_btv_bg}

\begin{figure*}[t]
  \centering
  \includegraphics[width=\linewidth,height=0.37\textheight,keepaspectratio]{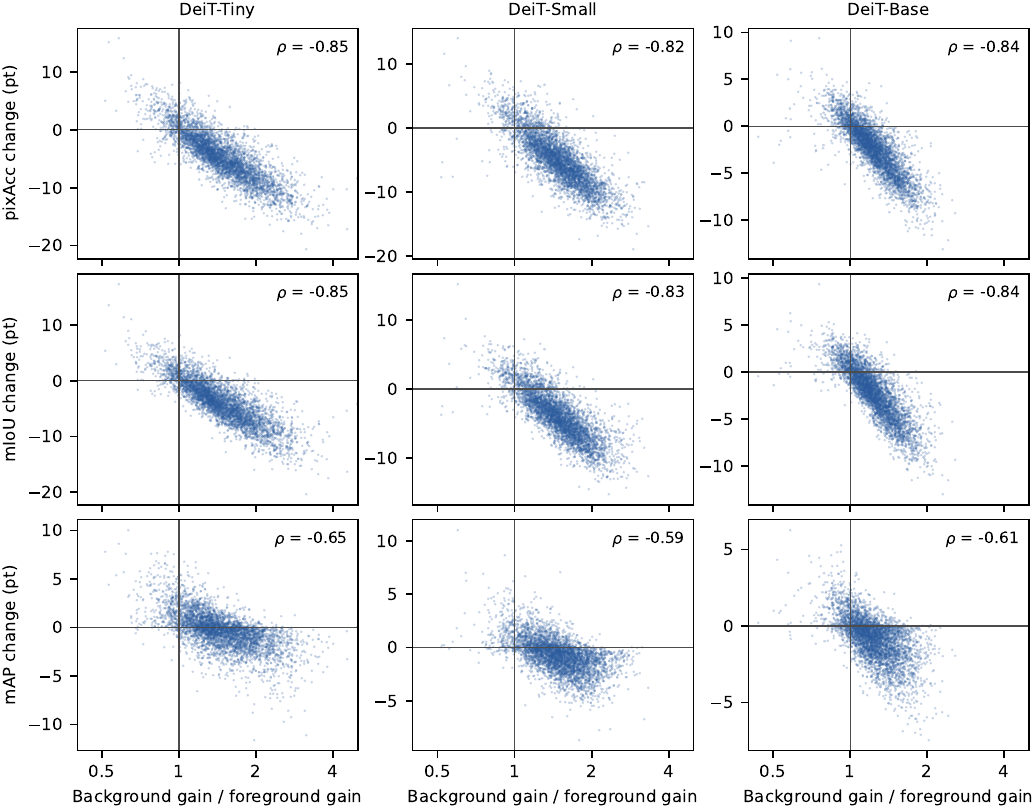}
  \caption{Change in the segmentation-test scores of each image when Bias-to-V is added to AttnLRP, against the background gain divided by the foreground gain of that image (DeiT, ImageNet-Segmentation, 4,276 images). The foreground is the object region of the image's segmentation mask, and the background is the rest. The gain of a region is the sum of the relevance over its pixels with Bias-to-V divided by that with AttnLRP; it equals the ratio of the mean relevance per pixel, because both sums run over the same pixels. mIoU is averaged over the two classes of each image. Each point is an image; $\rho$ is Spearman's rank correlation.}
  \label{fig:app_btv_scatter}
\end{figure*}

Figure~\ref{fig:app_btv_scatter} shows, for each image of the DeiT segmentation test, how much the total relevance in the background and in the foreground grows when Bias-to-V is added to AttnLRP, and how much the three segmentation-test metrics change. The images in which the background grows more than the foreground lose more in all three metrics.

\end{document}